\documentclass[10pt,twocolumn,letterpaper]{article}

\usepackage[pagenumbers]{cvpr}
\usepackage{placeins}
\usepackage{amsmath,amssymb}
\usepackage{algorithm}
\usepackage{algpseudocode}
\usepackage{booktabs}
\usepackage{graphicx}
\usepackage{array}
\usepackage{multirow}
\usepackage{comment}
\usepackage{adjustbox}
\usepackage[table]{xcolor}

\algtext*{EndIf}
\algtext*{EndFor}
\algrenewcommand\alglinenumber[1]{\scriptsize #1:}

\definecolor{bestgreen}{RGB}{172,220,164}
\definecolor{secondlime}{RGB}{226,236,170}
\definecolor{thirdyellow}{RGB}{248,220,160}
\definecolor{reviewgray}{gray}{0.35}

\newcommand{\best}[1]{\cellcolor{bestgreen}\textbf{#1}}
\newcommand{\second}[1]{\cellcolor{secondlime}\textbf{#1}}
\newcommand{\third}[1]{\cellcolor{thirdyellow}\textbf{#1}}

\usepackage{amsmath}
\usepackage{amsfonts}
\usepackage{amssymb}
\usepackage{bm}

\usepackage{graphicx}
\usepackage{booktabs}
\usepackage{multirow}
\usepackage{subcaption}

\usepackage{xcolor}
\usepackage{microtype}
\usepackage{enumitem}

\newcommand{\method}{\textsc{HeteroPhys}}

\usepackage[pagebackref,breaklinks]{hyperref}
\usepackage{url}

\title{HeteroPhys: Heterogeneous Physical Property Identification from Videos}

\author{
    Guhan Zhou \qquad
    Haihong Wang \qquad
    Xingyu Liu\\
    National University of Singapore\\
}

\begin{document}
\maketitle

\begin{abstract}
Recovering physical properties from videos is essential for predicting object dynamics beyond observed interactions, yet direct identification of spatially heterogeneous physical fields remains underexplored. We present HeteroPhys, a framework for recovering heterogeneous physical parameter fields from multi-view videos of deformable objects. HeteroPhys extracts Lagrangian motion and local deformation histories and represents material properties in constitutive coordinates separating volumetric and deviatoric responses. A hierarchical conditional diffusion model reconstructs fields from coarse structure to fine spatial variation, while permutation-invariant fusion integrates evidence from multiple interactions. The predicted dense fields are further refined through differentiable MPM optimization. We construct a benchmark with ground-truth heterogeneous fields across elastic and plasticine materials. Experiments show that HeteroPhys generalizes to unseen geometries, benefits from additional interaction evidence, and remains predictive under unseen interaction conditions.
\end{abstract}

\section{Introduction}
\label{sec:introduction}

Understanding object responses to forces is fundamental to physical reasoning, digital twins, and robotic manipulation. Beyond geometry and appearance, predicting dynamics under unseen conditions requires intrinsic properties such as stiffness, compressibility, and yielding. Recovering such properties from visual observations is the goal of vision-based system identification.

Recent methods combine visual reconstruction with physical simulation to identify material properties from videos~\citep{jaques2020physics,murthy2020gradsim,ma2021risp,li2023pacnerf,cai2024gic}. Classical formulations typically recover a compact set of parameters for an object, while subsequent work improves geometry-aware optimization~\citep{kaneko2024improving}, relaxes predefined material priors~\citep{zhao2025masiv}, or extends inverse physics to more challenging observations~\citep{rho2026monophysics}. More recent approaches introduce spatially resolved physical representations~\citep{wada2026mphygs,kim2026egophys,yin2026physcore}. However, identifying dense heterogeneous continuum parameter fields and evaluating them against physical ground truth remain underexplored.

Dense field identification is more ambiguous than estimating a few global parameters. Under limited excitation, different spatial regions and material responses are constrained unevenly, and distinct parameter fields may produce similar observed trajectories~\citep{holzschuh2023inversephysics}. Consequently, reproducing observed motion does not necessarily imply recovering the physical properties that generated it.  

\begin{figure}[!tb]
    \centering
    \includegraphics[width=\linewidth]{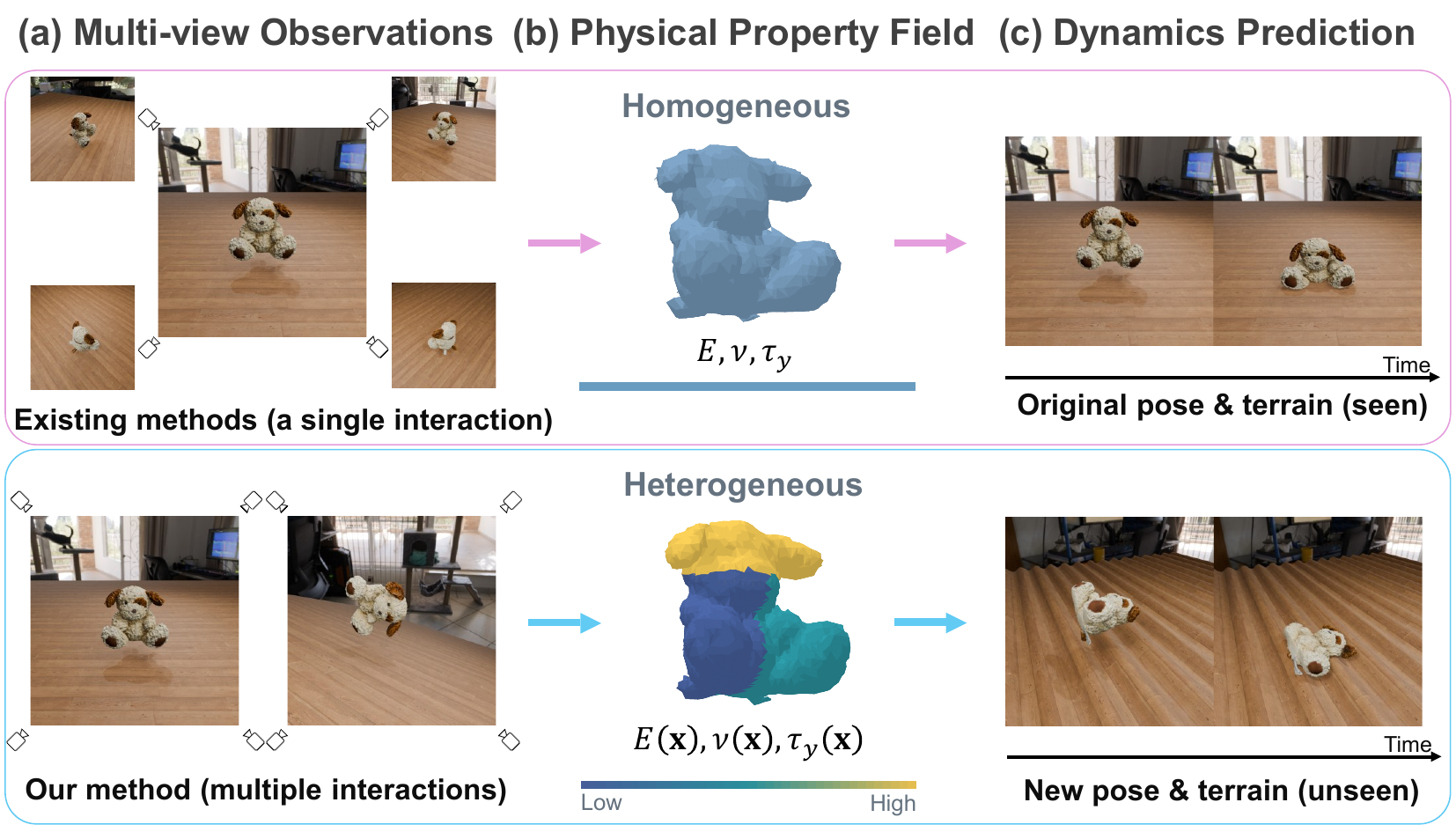}
    \caption{
    \textbf{Comparison with Previous Methods.}
    Previous visual system-identification settings often infer uniform physical properties
    from limited interaction evidence and evaluate the future state performance under the same interaction.
    In contrast, \method{} integrates complementary evidence from multiple interactions to recover
    spatially varying physical properties, which are then used to predict dynamics under unseen poses
    and environments.
    }
    \label{fig:comparison}
\end{figure}

As shown in Figure~\ref{fig:comparison}, we introduce \method{}, a framework that identifies spatially varying physical properties from multi-view videos of multiple interactions for prediction under unseen conditions, rather than fitting uniform properties from one interaction.
\method{} converts multi-view observations into Lagrangian motion and local deformation histories on a shared particle support and expresses material properties in bulk--shear constitutive coordinates that separate volumetric and deviatoric responses. A hierarchical conditional diffusion model first recovers coarse physical structure and then reconstructs finer spatial variation through residual field prediction. To reduce ambiguity from limited observations, a permutation-invariant module fuses evidence across interactions. At inference time, the diffusion model predicts a dense field proposal, which is projected into the feasible material domain and refined by differentiable MPM against the observed histories before being used under novel interaction conditions.

We evaluate \method{} on elastic and plasticine systems with ground-truth fields spanning homogeneous, piecewise, core--shell, and continuous distributions. This enables direct measurement of parameter identification accuracy, analysis of how additional interactions reduce ambiguity, and evaluation under unseen interactions.

Our contributions can be summarized as follows:
\begin{itemize}[leftmargin=*]
\item We formulate the problem of physical system identification from multi-view observations under multiple interactions and introduce \method{}, a framework combining diffusion inference and gradient descent that generates heterogeneous physical property fields with conditional diffusion and further refines them through differentiable MPM simulation and rendering.

\item We construct a large-scale dataset with explicit ground-truth heterogeneous physical property fields and diverse interaction conditions, providing a benchmark for physical-field identification from multi-view observations.

\item Experiments show that \method{} accurately recovers spatially varying physical properties, that multiple interactions provide complementary physical evidence that improves field identification, and that the recovered fields generalize to unseen interaction conditions.
\end{itemize}

\section{Related Work}
\label{sec:related}

\paragraph{Visual Physical System Identification.}
Visual system identification couples observations with differentiable dynamics to estimate material parameters ~\citep{jaques2020physics,murthy2020gradsim,ma2021risp}. PAC-NeRF ~\citep{li2023pacnerf} couples neural radiance fields with differentiable MPM to optimize geometry and physical parameters from rendered observations, later improved through Lagrangian particle optimization ~\citep{kaneko2024improving}. GIC ~\citep{cai2024gic} uses motion-factorized Gaussians to construct a continuum and renders simulated masks as guidance for physical identification, while other methods address spring-based representations ~\citep{zhong2024springgaus}, monocular observations ~\citep{rho2026monophysics}, and contact-rich multi-object scenes ~\citep{liu2026mosiv}. NeuMA ~\citep{cao2025neuma} and MASIV ~\citep{zhao2025masiv} augment or relax prescribed constitutive dynamics through learned material models. In contrast, we extract correspondence-preserving Lagrangian histories on shared canonical particles for dense physical-field identification.

\paragraph{Spatially Varying Physical Properties.}
Recent methods extend beyond homogeneous parameters. PhysTwin ~\citep{jiang2025phystwin} estimates dense spring-based properties through per-instance inverse modeling; M-PhyGs ~\citep{wada2026mphygs} identifies particle-level Young's modulus and density; EgoPhys ~\citep{kim2026egophys} predicts dense spring-stiffness fields for unseen objects; and PhysCoRe ~\citep{yin2026physcore} infers per-particle elasticity for predictive simulation. Related Gaussian representations also incorporate explicit physical dynamics ~\citep{xie2024physgaussian}. Unlike per-instance inverse fitting or spring-based fields, we learn internal continuum parameter fields from multi-view videos across multiple interactions, combining conditional diffusion with differentiable MPM refinement and field-level supervision and evaluation.

\paragraph{Probabilistic Inverse Physics.}
Limited observations admit multiple physically plausible solutions. Score-based methods have been explored for inverse physics ~\citep{holzschuh2023inversephysics}, while video-diffusion priors infer physical behavior for 3D assets ~\citep{huang2025dreamphysics,lin2025omniphysgs,liu2024physics3d,zhang2024physdreamer}. Our approach instead uses conditional diffusion to recover heterogeneous material fields, integrating evidence across interactions to reduce ambiguity.

\section{Method}
\label{sec:method}

\begin{figure*}[t]
\centering
\includegraphics[width=\textwidth]{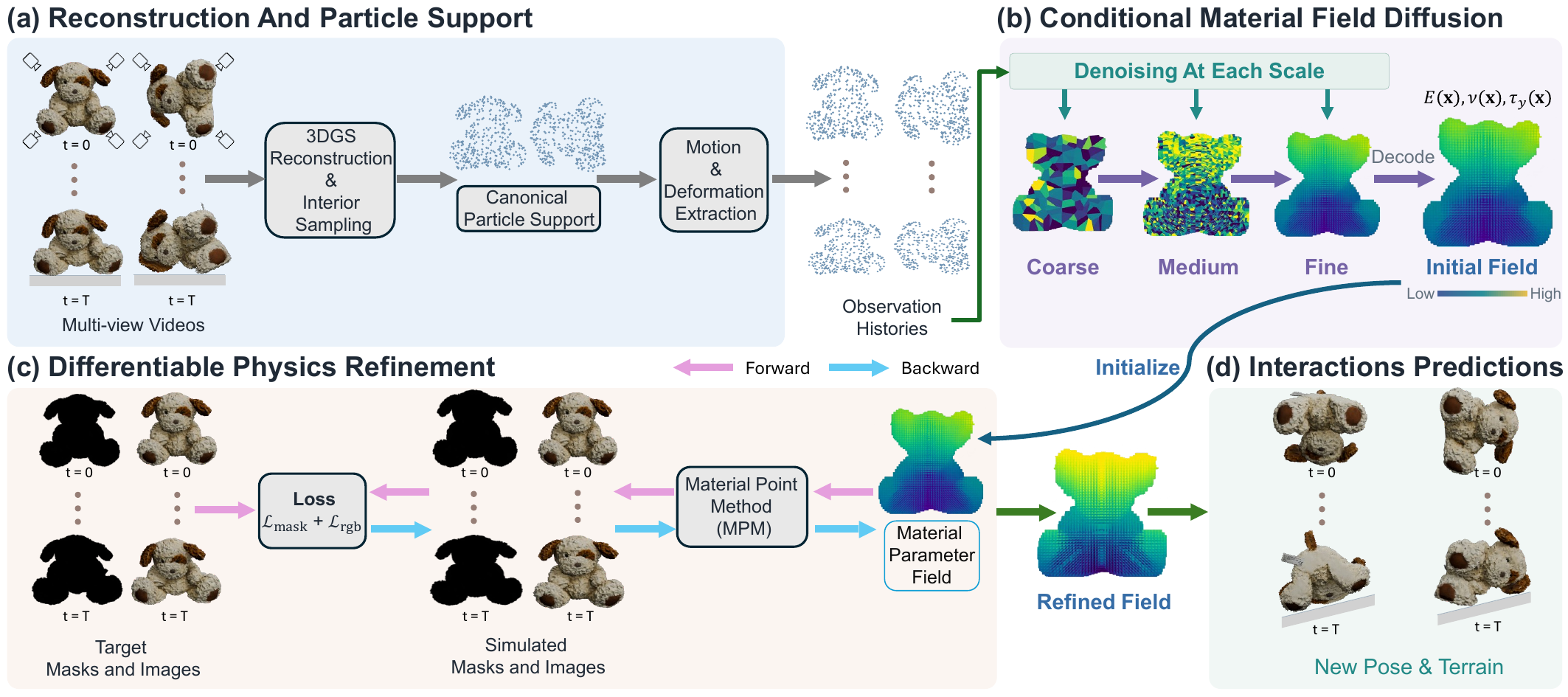}
\vspace{-2ex}
\caption{
\textbf{Overview of the HeteroPhys framework.}
    Given one or more calibrated multi-view interaction videos, we reconstruct
    a shared canonical particle representation and recover correspondence-preserving
    motion and local deformation histories. The observations are transformed into
    constitutively structured physical evidence and fused across interactions.
    A hierarchical residual diffusion model then recovers the heterogeneous
    physical-property field from coarse structure to fine spatial variation,
    which can be deployed for simulation under novel interaction conditions.
}
\label{fig:method overview}
\end{figure*}

The input comprises multi-view image sequences of the same object under one or more interactions. From these observations, our method recovers a spatially varying property field in three stages: reconstructing a shared visual and physical particle representation, generating a field with conditional diffusion, and refining it through differentiable simulation and rendering. Figure~\ref{fig:method overview} illustrates how interaction histories on shared particles are fused to infer a single field, which is refined against observed dynamics and used to predict novel interactions. The full procedure is given in Algorithm~\ref{alg:end-to-end-identification}.

\paragraph{Task And Deployment Objective.}
Let $\mathcal J$ denote the nonempty set of observed interactions. For each $j\in\mathcal J$, $\mathcal I^{(j)}$ is the multi-view image sequence, $\mathcal M^{(j)}$ its foreground masks, $\mathcal K^{(j)}$ the camera configuration, and $\mathbf G^{(j)}$ the interaction configuration. Interactions share the object and material field but differ in initial states and scene configurations. The material family $\chi$ is fixed for each deployment instance and selects both the constitutive model and field dimension: elastic fields use Young's modulus and Poisson's ratio $(E,\nu)$ with $d_\chi=2$, whereas plastic fields additionally use yield stress $\tau_y$ with $d_\chi=3$. Given the multi-view image sequences, foreground masks, camera configurations, and interaction configurations of all observed interactions, our goal is to identify a single internal material field that consistently explains all observed responses. Training uses synthetic fields and histories, while deployment uses reconstructed observations.

\subsection{Reconstruction and Particle Support}
\label{sec:method-reconstruction}
The input is visual, whereas the target is an unseen internal property field. To bridge this gap, we first reconstruct the object using dynamic 3D Gaussian representations \citep{kerbl20233d,luiten2024dynamic}, which describe its geometry, appearance, and visible motion and can be rendered from the observed cameras.
The reconstructed Gaussians mainly describe the visible surface, whereas the target material field extends throughout the volume and therefore lacks an internal carrier. Given the internal-particle spacing $\Delta x_{\mathrm{mpm}}$, we jointly denote Gaussian reconstruction and interior sampling by
\begin{equation}
\begin{aligned}
(\mathcal Q_{\mathrm{can}},\mathbf X_{\mathrm{can}})
&=\operatorname{ConstructParticles}\!\bigl(\\
&\quad \{\mathcal I^{(j)},\mathcal M^{(j)},\mathcal K^{(j)}\}_{j\in\mathcal J};\Delta x_{\mathrm{mpm}}\bigr).
\end{aligned}
\end{equation}
Here $\operatorname{ConstructParticles(\cdot)}$ reconstructs a canonical dynamic Gaussian model from the multi-view observations and samples its enclosed volume at spacing $\Delta x_{\mathrm{mpm}}$ to form a shared internal-particle support. Its outputs are the dynamic Gaussian representation $\mathcal Q_{\mathrm{can}}$ and the internal-particle coordinates $\mathbf X_{\mathrm{can}}$. The Gaussians retain appearance and participate in rendering, whereas the internal particles carry the spatially varying material field used by diffusion and physical simulation.

We bind the internal particles to the reconstructed Gaussian motion. For each interaction, trajectory recovery and physical feature extraction are summarized as
\begin{equation}
\begin{aligned}
\mathbf H_{\mathrm{obs}}^{(j)}&=\operatorname{ExtractMotion}\!\bigl(
\mathcal I^{(j)},\mathcal M^{(j)},\mathcal K^{(j)};\\
&\qquad\mathcal Q_{\mathrm{can}},\mathbf X_{\mathrm{can}},\mathbf G^{(j)}\bigr),
\quad j\in\mathcal J.
\end{aligned}
\end{equation}
Here $\operatorname{ExtractMotion}(\cdot)$ binds the shared internal particles to the reconstructed Gaussian motion for interaction $j$ and extracts their time-varying physical evidence. Its output $\mathbf H_{\mathrm{obs}}^{(j)}$ contains internal-particle positions, velocities, and local volumetric and shear changes. Trajectories share particle identities across interactions; local deformation is estimated from neighboring motion.

\subsection{Conditional Material-Field Diffusion}
\label{sec:method-diffusion}
Motion and deformation evidence is incomplete and noisy because it is inferred from limited visual observations. We therefore first use a conditional diffusion model~\citep{ho2020ddpm} to estimate the physical properties on the internal particles while representing the uncertainty in the possible solutions. This is important because the inverse problem is ambiguous: different internal material fields can produce similar visible trajectories, especially when observations are limited.

\paragraph{Multi-Interaction Conditioning.}
At each resolution $s$, we combine all observed responses into a single condition,
\begin{equation}
\mathbf C^{(s)}=\operatorname{Fuse}_s\!\left(\{(\mathbf H_{\mathrm{obs}}^{(j)},\mathbf G^{(j)})\}_{j\in\mathcal J}\right).
\end{equation}
Here $\operatorname{Fuse}_s(\cdot)$ encodes each interaction history together with its configuration, aggregates the resulting interaction features in a permutation-invariant manner~\citep{zaheer2017deepsets}, and returns the resolution-specific condition $\mathbf C^{(s)}$. Different interactions excite different regions and material responses, providing complementary evidence that reduces single-trajectory ambiguity.

\paragraph{Diffusion Training.}
The training noise schedule is $\{\bar\alpha_t\}_{t=0}^{T}$. At each resolution, a Point Transformer~\citep{zhao2021pointtransformer} adopts velocity prediction~\citep{salimans2022progressive}: we progressively corrupt ground-truth material fields on the internal particles and train $\mathbf V_{\theta_s}$ to predict the corresponding velocity from the noisy field, the fused condition, and the time step. The model learns to connect each candidate field with the reconstructed motion it must explain. To mitigate information loss in visual reconstruction, training mixes reconstructed and ground-truth trajectories to retain clean-trajectory capability while improving robustness; inference uses reconstructed trajectories only. We denote the resulting collection of trained diffusion parameters by $\theta$, with $\theta_s$ referring to the parameters at resolution $s$.

\paragraph{Coarse-To-Fine Generation.}
Broad responses constrain large material regions more reliably than subtle local variations. We therefore perform inference from coarse to fine, following the general cascade principle~\citep{ho2022cascaded}. We denote the ordered set of these resolutions by $\mathcal S$ (with $\mathrm{coarse}$ and $\mathrm{fine}$ denoting its first and last resolutions, respectively). The coarsest resolution recovers the global layout. At every finer resolution, the recovered parent field is transferred by
\begin{equation}
\widehat{\mathbf Z}_0^{(s)}=\operatorname{Interp}_s\!\left(\widehat{\mathbf Z}_0^{(s^-)}\right)+\mathbf Z_{\tau_0,\mathrm{diff}}^{(s)},\qquad s\neq\mathrm{coarse}, 
\end{equation}
where $s^-$ is the coarser resolution, $\operatorname{Interp}_s(\cdot)$ transfers its field by inverse-distance point interpolation~\citep{qi2017pointnetplusplus}, and $\mathbf Z_{\tau_0,\mathrm{diff}}^{(s)}$ is the newly generated residual. 

\paragraph{Inference.}
We use the reverse-time schedule $0=\tau_0<\cdots<\tau_L=T$. At resolution $s$, $\mathbf Z_{\tau_t,\mathrm{diff}}^{(s)}$ denotes the noisy material-field residual at reverse time $\tau_t$, initialized by $\mathbf Z_{\tau_L,\mathrm{diff}}^{(s)}\sim\mathcal N(\mathbf0,\mathbf I)$. At reverse step $\tau_t$, the denoiser $\mathbf V_{\theta_s}$ maps the current noisy residual field, fused condition, and time step to the velocity prediction $\widehat{\mathbf V}_{\tau_t}^{(s)}=\mathbf V_{\theta_s}(\mathbf Z_{\tau_t,\mathrm{diff}}^{(s)},\mathbf C^{(s)},\tau_t)$. We use the deterministic reverse update \citep{song2021ddim}:
\begin{equation}
\begin{aligned}
\mathbf Z_{\tau_{t-1},\mathrm{diff}}^{(s)}={}
\left[\sqrt{\bar\alpha_{\tau_{t-1}}\bar\alpha_{\tau_t}}
+\sqrt{(1-\bar\alpha_{\tau_{t-1}})(1-\bar\alpha_{\tau_t})}\right]
\mathbf Z_{\tau_t,\mathrm{diff}}^{(s)}\\
+\left[\sqrt{(1-\bar\alpha_{\tau_{t-1}})\bar\alpha_{\tau_t}}
-\sqrt{\bar\alpha_{\tau_{t-1}}(1-\bar\alpha_{\tau_t})}\right]
\widehat{\mathbf V}_{\tau_t}^{(s)}.
\end{aligned}
\end{equation}
This equation advances the noisy residual field by removing the component indicated by the predicted velocity under the prescribed noise schedule. The finest recovered field is the diffusion prediction, $\mathbf P_{\mathrm{pred}}=\widehat{\mathbf Z}_0^{(\mathrm{fine})}$. Training histories, physical coordinates, multi-scale fusion, and sampling are detailed in Supplementary Secs.~\ref{app:history-source}--\ref{app:method-34-35}.

\subsection{Differentiable MPM Gradient Descent}
\label{sec:method-refinement}
We use MPM~\citep{jiang2016material} as the physical simulator because its particle representation naturally handles large deformation, contact, and topology changes. The diffusion output provides a strong prior but may not exactly reproduce the observed motion, so we refine it against the input views. We set $\widehat{\mathbf P}_0=\mathbf P_{\mathrm{pred}}$ and use the gradient descent schedule $\mathcal R=\{\eta_r\}_{r=0}^{R-1}$.

\paragraph{Simulation And Rendering.}
At step $r$, each observed interaction is simulated with the shared field $\widehat{\mathbf P}_r$ and configuration $\mathbf G^{(j)}$. The simulated internal particles drive the reconstructed Gaussians, which are rendered using $\mathcal K^{(j)}$ and compared with $\mathcal I^{(j)}$ and $\mathcal M^{(j)}$. The function $\mathcal L_{\mathrm{render}}$ denotes the image-space discrepancy obtained by differentiably simulating the internal particles, driving the bound Gaussians, and comparing their renderings with the observed images inside the masks. Summing over interactions gives $\mathcal L_r=\sum_{j\in\mathcal J}\mathcal L_{\mathrm{render}}(\widehat{\mathbf P}_r;\mathcal Q_{\mathrm{can}},\mathbf X_{\mathrm{can}},\mathcal I^{(j)},\mathcal M^{(j)},\mathcal K^{(j)},\mathbf G^{(j)})$.

\paragraph{Differentiable Update.}
The reconstruction, particle binding, and appearance remain fixed; only the material field is optimized. Gradients pass from the rendering loss through Gaussian driving and the differentiable MPM rollout to the internal-particle properties, yielding $\widehat{\mathbf P}_{r+1}=\widehat{\mathbf P}_r-\eta_r\nabla_{\widehat{\mathbf P}_r}\mathcal L_r$. After the scheduled updates, the final field is $\widehat{\mathbf P}_{\mathrm{deploy}}=\widehat{\mathbf P}_R$. Updates with non-finite losses or gradients, or unsafe simulation states, are rejected (Supplementary Sec.~\ref{app:mpm-refinement}).

\begin{figure*}[!tb]
\begin{minipage}{\textwidth}
\captionsetup{type=algorithm,labelformat=default,skip=2pt}
\hrule
\vspace{2pt}
\caption{End-to-end physical property field identification}
\label{alg:end-to-end-identification}
\hrule
\smallskip
\footnotesize
\begin{algorithmic}[1]
\setlength{\itemsep}{0pt}
\Require $\{\mathcal I^{(j)},\mathcal M^{(j)},\mathcal K^{(j)},\mathbf G^{(j)}\}_{j\in\mathcal J}$, $\chi,\Delta x_{\mathrm{mpm}},\theta,\mathcal S,\{\bar\alpha_t\}_{t=0}^{T},0=\tau_0<\cdots<\tau_L=T,\mathcal R=\{\eta_r\}_{r=0}^{R-1}$
\State Initialize the $\chi$-specific diffusion model and MPM constitutive law \Comment{Select field channels and dimension}
\Statex \textbf{// Reconstruction and Particle Support}
\State $(\mathcal Q_{\mathrm{can}},\mathbf X_{\mathrm{can}})\gets\operatorname{ConstructParticles}(\{\mathcal I^{(j)},\mathcal M^{(j)},\mathcal K^{(j)}\}_{j\in\mathcal J};\Delta x_{\mathrm{mpm}})$ \Comment{Reconstruct shell and sample its interior}
\For{$j\in\mathcal J$}
    \State $\mathbf H_{\mathrm{obs}}^{(j)}\gets\operatorname{ExtractMotion}(\mathcal I^{(j)},\mathcal M^{(j)},\mathcal K^{(j)};\mathcal Q_{\mathrm{can}},\mathbf X_{\mathrm{can}},\mathbf G^{(j)})$ \Comment{Extract particle-wise motion evidence}
\EndFor
\Statex \textbf{// Conditional Material-Field Diffusion}
\For{$s\in\mathcal S$ from coarse to fine} \Comment{Resolve global structure before local detail}
    \State $\mathbf C^{(s)}\gets\operatorname{Fuse}_s(\{(\mathbf H_{\mathrm{obs}}^{(j)},\mathbf G^{(j)})\}_{j\in\mathcal J})$ \Comment{Fuse complementary interactions}
    \State $\mathbf Z_{\tau_L,\mathrm{diff}}^{(s)}\sim\mathcal N(\mathbf0,\mathbf I)$ \Comment{Initialize the residual at this resolution from noise}
    \For{$t=L,\ldots,1$}
        \State $\widehat{\mathbf V}_{\tau_t}^{(s)}\gets\mathbf V_{\theta_s}(\mathbf Z_{\tau_t,\mathrm{diff}}^{(s)},\mathbf C^{(s)},\tau_t)$ \Comment{Predict velocity for the deterministic reverse update}
        \State $\mathbf Z_{\tau_{t-1},\mathrm{diff}}^{(s)}\gets\left[\sqrt{\bar\alpha_{\tau_{t-1}}\bar\alpha_{\tau_t}}+\sqrt{(1-\bar\alpha_{\tau_{t-1}})(1-\bar\alpha_{\tau_t})}\right]\mathbf Z_{\tau_t,\mathrm{diff}}^{(s)}+\left[\sqrt{(1-\bar\alpha_{\tau_{t-1}})\bar\alpha_{\tau_t}}-\sqrt{\bar\alpha_{\tau_{t-1}}(1-\bar\alpha_{\tau_t})}\right]\widehat{\mathbf V}_{\tau_t}^{(s)}$
    \EndFor
    \State $\widehat{\mathbf Z}_0^{(s)}\gets\mathbf Z_{\tau_0,\mathrm{diff}}^{(s)}$; if $s\neq\mathrm{coarse}$, add $\operatorname{Interp}_s(\widehat{\mathbf Z}_0^{(s^-)})$
\EndFor
\Statex \textbf{// Differentiable MPM Gradient Descent}
\State $\widehat{\mathbf P}_0\gets\widehat{\mathbf Z}_0^{(\mathrm{fine})}$ \Comment{Initialize from the diffusion prediction}
\For{$r=0,\ldots,R-1$} \Comment{Follow the prescribed MPM schedule}
    \State $\mathcal L_r\gets\sum_{j\in\mathcal J}\mathcal L_{\mathrm{render}}(\widehat{\mathbf P}_r;\mathcal Q_{\mathrm{can}},\mathbf X_{\mathrm{can}},\mathcal I^{(j)},\mathcal M^{(j)},\mathcal K^{(j)},\mathbf G^{(j)})$ \Comment{Simulate, drive Gaussians, and render}
    \State $\widehat{\mathbf P}_{r+1}\gets\widehat{\mathbf P}_r-\eta_r\nabla_{\widehat{\mathbf P}_r}\mathcal L_r$ \Comment{Backpropagate to the material field}
\EndFor
\State \Return $\widehat{\mathbf P}_R$ \Comment{Final field}
\end{algorithmic}
\smallskip
\hrule
\end{minipage}
\end{figure*}

\section{Experiments}
\label{sec:experiments}

We evaluate \method{} on heterogeneous field recovery for unseen geometries, the effect of multiple interactions on identification accuracy and ambiguity, and generalization to unseen interactions. We further conduct controlled ablations to analyze the contribution of the major design choices.

\subsection{Experimental Setup}
\label{sec:exp_setup}

\begin{figure}[!tb]
    \centering
    \includegraphics[width=\linewidth]{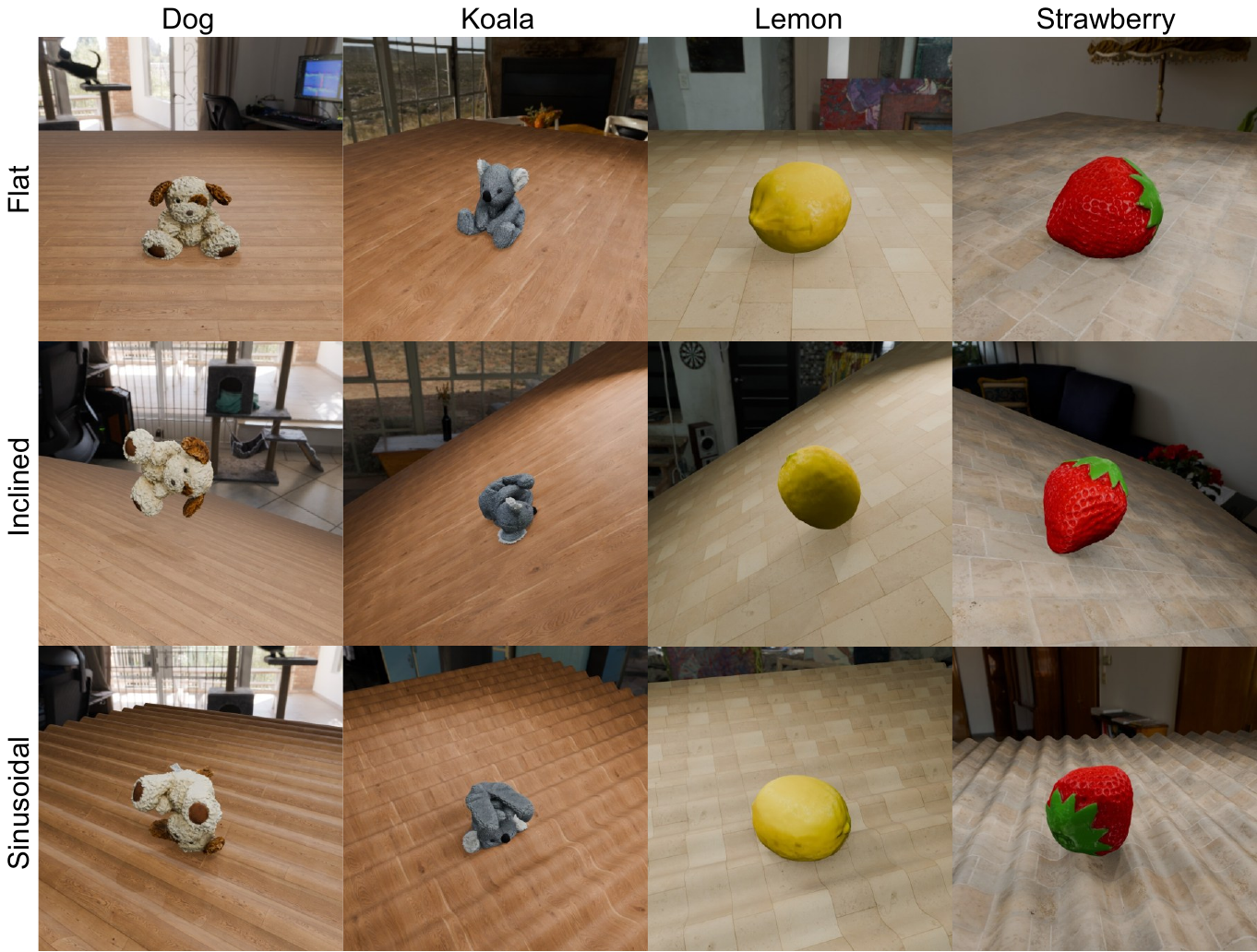}
    \vspace{-2ex}
    \caption{
    \textbf{Overview of the HeteroPhys benchmark.}
    Representative unseen objects and interaction conditions used for evaluation.
    }
    \label{fig:dataset_overview}
\end{figure}

\paragraph{Dataset.}
Synthetic data provides ground-truth internal fields for direct supervision and quantitative evaluation, which are not directly observable from ordinary RGB videos.
We construct a benchmark with ground-truth physical fields for two constitutive families, \emph{Elastic} and \emph{Plasticine}. Test histories are reconstructed from synthetic videos, not simulator ground truth.
The training set contains 20 object geometries per material family (40 in total), while evaluation uses eight geometrically unseen objects, with four objects per material family.
Each evaluation object is instantiated under five distribution types: one homogeneous distribution and four heterogeneous distributions (two-region, three-region, core--shell, and continuous gradient). We generate two independent physical-field realizations for every object--distribution pair, giving $8\times5\times2=80$ evaluation records in total.
For every object--field realization, we generate 12 interactions with different initial poses and terrains while keeping the canonical particle identities and physical field unchanged.
The diffusion models are trained with a randomly sampled number of observed interactions
$N_{\mathrm{obs}}\in\{1,2,4\}$.
Experiment~1 evaluates the four heterogeneous distributions, while the homogeneous subset is used for the controlled cross-method comparison in Sec.~\ref{sec:future_prediction}.
Figure~\ref{fig:dataset_overview} provides a summary of the benchmark.
The heterogeneous labels denote stochastic field families with varying layouts and property values; their generation and interior variation are detailed in Supplementary Sec.~\ref{app:datasets}.

\paragraph{Field-Recovery Metrics.}
We evaluate the recovered field $\hat{P}$ using the coefficient of determination $R^2$. To account for differences between reconstruction-injected and simulator-native particle supports, predictions are interpolated to ground-truth object-particle locations; fixed scene rows are excluded. Our primary metric uses $(\log K,\log G)$ for Elastic and $(\log K,\log G,\log\gamma_y)$ for Plasticine, where $K$ and $G$ denote bulk and shear moduli, and $\gamma_y$ denotes plastic yield strain. These coordinates separate volumetric and deviatoric responses. Scores are computed per field realization and parameter channel, averaged within each object--distribution pair, and macro-averaged across active channels. We additionally report MAE in $(\log E,\nu,\log\tau_y)$ where applicable. Parameter-wise results in both coordinate systems are provided in Supplementary Sec.~\ref{app:field_parameter_results}.

\paragraph{Future-Prediction Metrics.}
For unseen-interaction prediction, we report Chamfer Distance (CD)~\citep{fan2017pointset}, Peak Signal-to-Noise Ratio (PSNR)~\citep{wang2009mse}, and Structural Similarity Index Measure (SSIM)~\citep{wang2004ssim}, using identical target frames, point sampling, rendered views, and metric implementations across methods.

\subsection{Heterogeneous Physical Field Recovery}
\label{sec:field_recovery}

Our primary experiment asks whether \method{} recovers the heterogeneous physical property field itself on geometrically unseen objects.
This is stricter than evaluating motion alone, since distinct fields can produce similar trajectories under limited observations.

\begin{figure*}[!tb]
\centering
\includegraphics[width=0.82\textwidth]{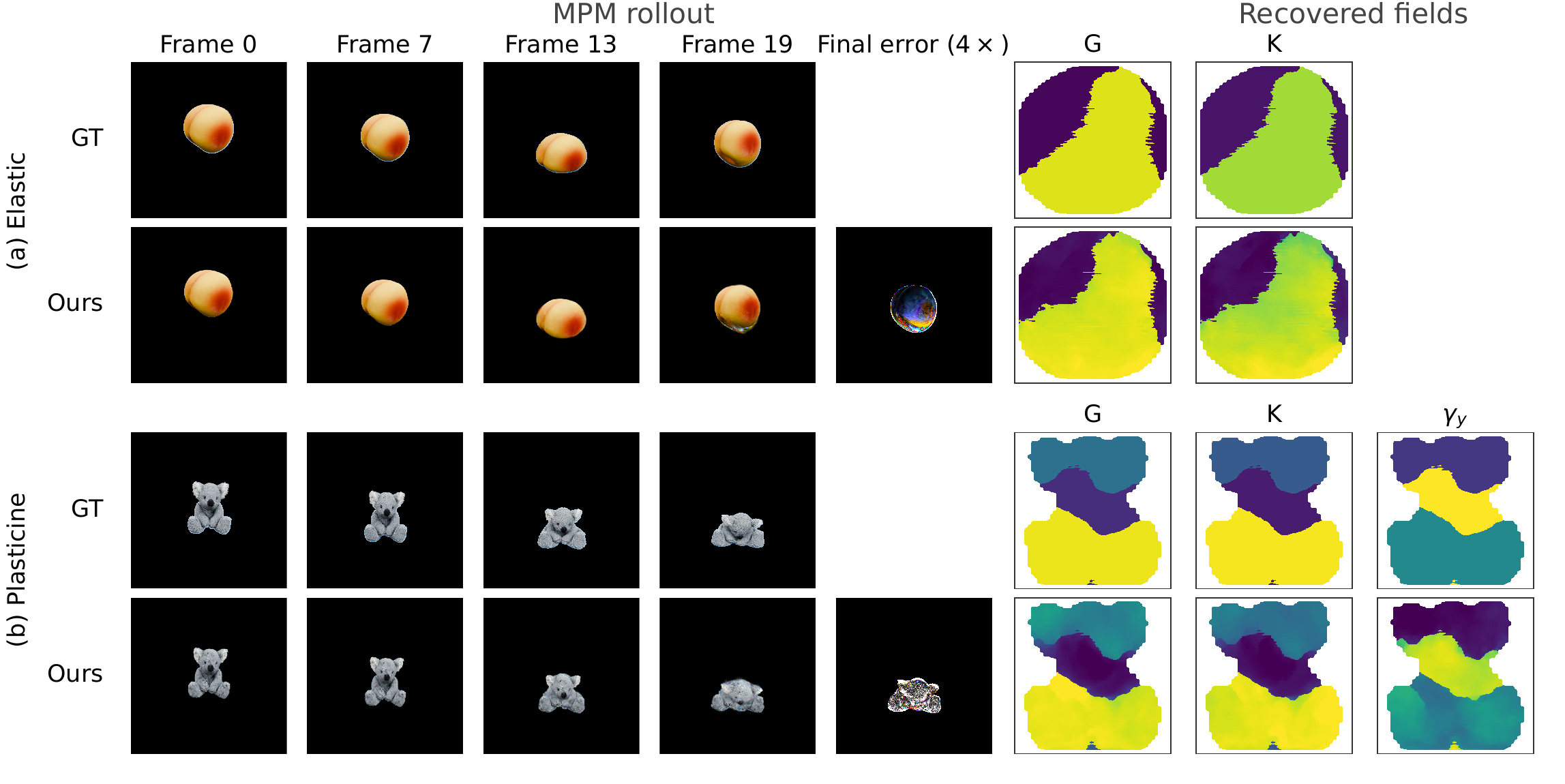}
\vspace{-3ex}
\caption{
\textbf{Heterogeneous physical field recovery on unseen objects.}
\method{} predicts spatial physical parameters in canonical object coordinates, including piecewise heterogeneous fields, internal core--shell variation, and continuously varying gradient fields.
}
\label{fig:field_recovery}
\vspace{-2ex}
\end{figure*}

Table~\ref{tab:field_r2} reports direct field recovery across the four heterogeneous distributions using the bulk--shear $R^2$ defined in Sec.~\ref{sec:exp_setup}.
Each entry macro-averages the active physical channels of the corresponding constitutive family. The mean score is $0.7255$ across unseen geometries, and performance remains strong across all four heterogeneous distribution types, indicating that the recovered fields are not tied to a single spatial pattern.
Figure~\ref{fig:field_recovery} directly visualizes recovered fields for both constitutive families using identical physical-value ranges for ground truth and prediction.

In Figure~\ref{fig:field_recovery}, the predicted slices retain the broad material-region layout in both examples, while transitions are smoother than GT; the rollouts provide a complementary check of the resulting deformation.

\begin{table}[!tb]
\centering
\caption{
Heterogeneous physical field recovery on \textbf{unseen object geometries}.
}
\vspace{-2ex}
\label{tab:field_r2}
\resizebox{\linewidth}{!}{
\begin{tabular}{lccccc}
\toprule
Object
& Two-region
& Three-region
& Core--shell
& Gradient
& Mean \\
\midrule
Lemon
& 0.9264
& 0.8400
& 0.8458
& 0.8685
& 0.8702 \\

Orange
& 0.6606
& 0.9452
& 0.9307
& 0.8333
& 0.8425 \\

Peach
& 0.9073
& 0.7207
& 0.6354
& 0.8133
& 0.7691 \\

Strawberry
& 0.7804
& 0.7267
& 0.8063
& 0.8654
& 0.7947 \\

Bear
& 0.8673
& 0.3451
& 0.8991
& 0.4543
& 0.6415 \\

Dog
& 0.7026
& 0.6355
& 0.7237
& 0.6202
& 0.6705 \\

Koala
& 0.1808
& 0.7943
& 0.7167
& 0.6001
& 0.5730 \\

Shark
& 0.9658
& 0.4626
& 0.4137
& 0.7289
& 0.6427 \\

\midrule
\textbf{Mean}
& \textbf{0.7489}
& \textbf{0.6838}
& \textbf{0.7464}
& \textbf{0.7230}
& \textbf{0.7255} \\

\bottomrule
\end{tabular}}
\end{table}

The conventional parameters are calculated directly from the same recovered bulk--shear field by an invertible constitutive conversion. Their individual $R^2$ scores can differ because conversion combines channel errors and each target has a different spatial variance; Supplementary Sec.~\ref{app:decoded-error-analysis} quantifies these effects on the same fields.
\subsection{Multi-Interaction Evidence Reduces Physical Ambiguity}
\label{sec:multi_interaction}

A single observed interaction generally does not uniquely constrain a dense heterogeneous physical field.
We therefore evaluate how identification changes as the same object--field realization is observed under
$N_{\mathrm{obs}}\in\{1,2,4\}$ different interactions.
Because the object and physical field remain fixed, this experiment isolates the contribution of additional physical evidence.

\begin{figure*}[!tb]
\centering
\includegraphics[width=0.82\textwidth]{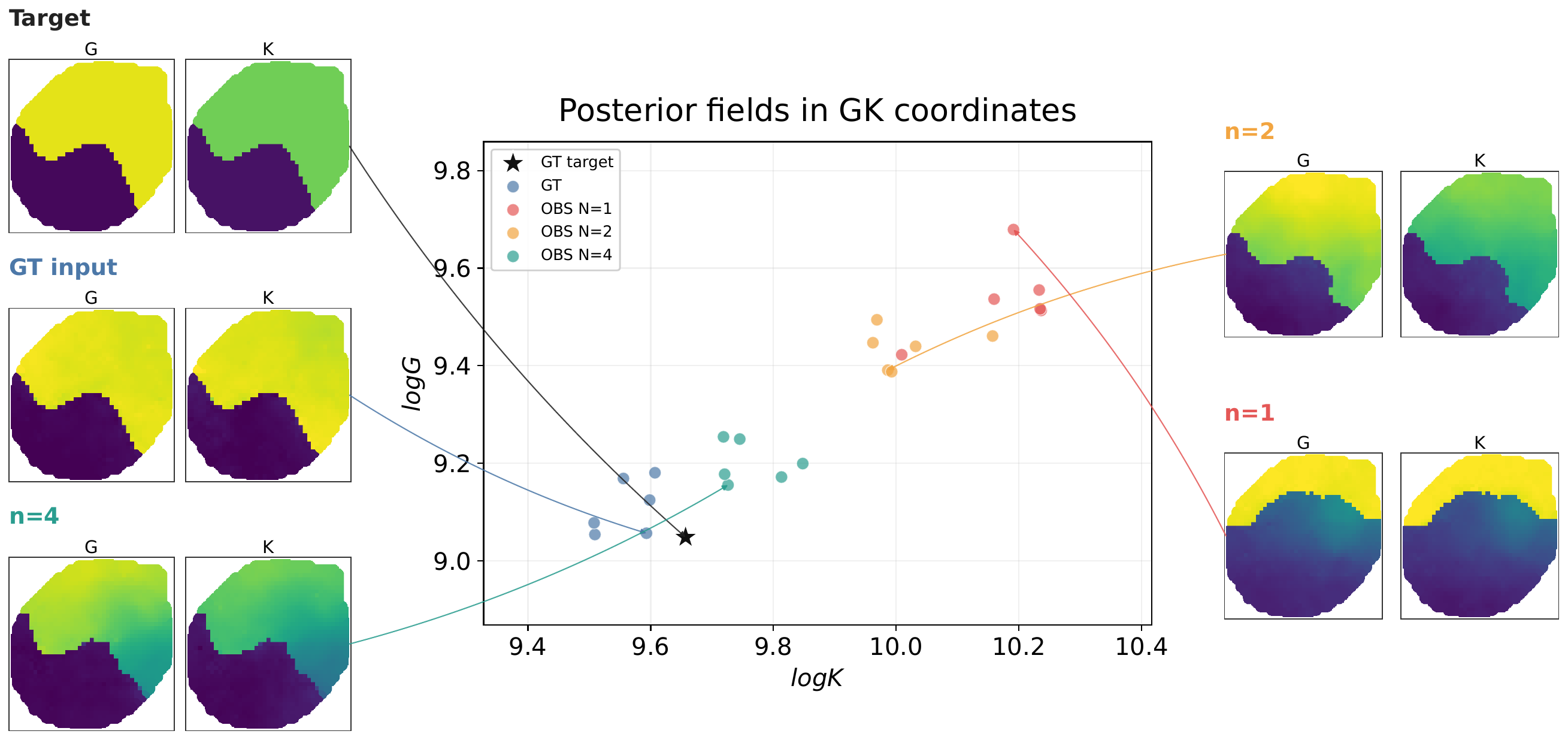}
\vspace{-2ex}
\caption{
\textbf{Additional interaction evidence reduces physical ambiguity.}
More observed interactions improve field recovery while reducing dispersion among conditional field samples.
}
\label{fig:interaction_ambiguity}
\end{figure*}

Identification accuracy is measured using the same bulk--shear $R^2$ as in Sec.~\ref{sec:exp_setup}.
To additionally characterize ambiguity in the learned conditional solution space, we draw $S$ field samples from different diffusion initializations.
After channel-wise log transformation and normalization to a common scale for this diagnostic only, we define
$
D_{\mathrm{field}}
=
\frac{1}{MC}
\sum_{j=1}^{M}
\sum_{c=1}^{C}
\operatorname{Std}_{s=1,\ldots,S}
[\widehat{\widetilde z}_{j,c}^{(s)}].
\label{eq:field_dispersion}
$.
Lower dispersion indicates that fewer substantially different physical fields remain compatible with the observations.
Figure~\ref{fig:interaction_ambiguity} shows how field recovery and conditional sample dispersion change with additional interaction evidence.
Table~\ref{tab:objectwise_interactions} reports the corresponding object-wise results. Increasing $N_{\mathrm{obs}}$ from $1$ to $4$ raises the mean $R^2$ from $0.0488$ to $0.7255$ while reducing field dispersion from $0.5657$ to $0.2910$, confirming that complementary interactions improve accuracy and reduce ambiguity.

\begin{table}[!tb]
\centering
\caption{
Object-wise effect of \textbf{multi-interaction evidence}.
}
\vspace{-2ex}
\label{tab:objectwise_interactions}
\resizebox{\linewidth}{!}{
\begin{tabular}{lcccccc}
\toprule
& \multicolumn{3}{c}{$R^2 \uparrow$}
& \multicolumn{3}{c}{Field Dispersion $\downarrow$} \\
\cmidrule(lr){2-4}\cmidrule(lr){5-7}
Object
& $N_{\mathrm{obs}}=1$
& $N_{\mathrm{obs}}=2$
& $N_{\mathrm{obs}}=4$
& $N_{\mathrm{obs}}=1$
& $N_{\mathrm{obs}}=2$
& $N_{\mathrm{obs}}=4$ \\
\midrule
Lemon
& 0.2250 & 0.4347 & 0.8702
& 0.4869 & 0.2551 & 0.1977 \\

Orange
& 0.1675 & 0.3565 & 0.8425
& 0.4668 & 0.4611 & 0.2147 \\

Peach
& 0.3303 & 0.3109 & 0.7691
& 0.5047 & 0.4590 & 0.2788 \\

Strawberry
& 0.1544 & 0.0348 & 0.7947
& 0.5128 & 0.7349 & 0.2512 \\

Bear
& -0.3716 & 0.2202 & 0.6415
& 0.8344 & 0.5180 & 0.3462 \\

Dog
& -0.0131 & 0.2653 & 0.6705
& 0.5359 & 0.4641 & 0.3168 \\

Koala
& 0.0489 & 0.2021 & 0.5730
& 0.7123 & 0.6539 & 0.4732 \\

Shark
& -0.1513 & -0.5278 & 0.6427
& 0.4720 & 0.6389 & 0.2493 \\

\midrule
\textbf{Mean}
& \textbf{0.0488}
& \textbf{0.1621}
& \textbf{0.7255}
& \textbf{0.5657}
& \textbf{0.5231}
& \textbf{0.2910} \\

\bottomrule
\end{tabular}}
\vspace{-2ex}
\end{table}

\begin{table*}[!tb]
\centering
\caption{
\textbf{Prediction under unseen interactions} for heterogeneous physical fields.
}
\vspace{-2ex}
\label{tab:hetero_prediction}
\resizebox{0.95\textwidth}{!}{
\begin{tabular}{llccccccccc}
\toprule
Setting
& Metric
& Lemon
& Orange
& Peach
& Strawberry
& Bear
& Dog
& Koala
& Shark
& Mean \\
\midrule
\multirow{3}{*}{New Pose}
& CD $\downarrow$
& 0.00013 & 0.00014 & 0.00014 & 0.00014 & 0.00013 & 0.00011 & 0.00013 & 0.00009 & 0.00013 \\

& PSNR $\uparrow$
& 32.70849 & 34.92677 & 33.63071 & 32.81581 & 29.11582 & 29.92995 & 29.07259 & 32.84033 & 31.88006 \\

& SSIM $\uparrow$
& 0.98173 & 0.98675 & 0.98310 & 0.96869 & 0.97483 & 0.97848 & 0.97355 & 0.98785 & 0.97937 \\

\midrule
\multirow{3}{*}{New Terrain}
& CD $\downarrow$
& 0.00015 & 0.00015 & 0.00015 & 0.00015 & 0.00013 & 0.00012 & 0.00015 & 0.00010 & 0.00014 \\

& PSNR $\uparrow$
& 33.45241 & 34.28873 & 34.20418 & 34.18913 & 30.77858 & 30.78410 & 29.35194 & 34.02240 & 32.63393 \\

& SSIM $\uparrow$
& 0.98525 & 0.98377 & 0.98532 & 0.98018 & 0.97993 & 0.98166 & 0.97544 & 0.98919 & 0.98259 \\

\midrule
\multirow{3}{*}{New Pose + Terrain}
& CD $\downarrow$
& 0.00015 & 0.00015 & 0.00015 & 0.00015 & 0.00015 & 0.00012 & 0.00014 & 0.00010 & 0.00014 \\

& PSNR $\uparrow$
& 33.41309 & 35.40853 & 34.86339 & 34.16202 & 30.25054 & 30.40162 & 29.79010 & 33.91817 & 32.77593 \\

& SSIM $\uparrow$
& 0.98478 & 0.98905 & 0.98783 & 0.97779 & 0.97940 & 0.98140 & 0.97731 & 0.99096 & 0.98356 \\
\bottomrule
\end{tabular}}
\end{table*}

\begin{table*}[!tb]
  \centering
  \caption{
  \textbf{Future-state prediction} on the homogeneous subset under New Pose + New Terrain. {\setlength{\fboxsep}{0.5pt}\colorbox{bestgreen}{\textbf{First}}}, {\setlength{\fboxsep}{0.5pt}\colorbox{secondlime}{\textbf{second}}}, and {\setlength{\fboxsep}{0.5pt}\colorbox{thirdyellow}{\textbf{third}}} denote the top three ranked results.
  }
  \vspace{-2ex}
  \label{tab:cross_method_prediction}
  \small
  \resizebox{0.95\textwidth}{!}{%
  \begin{tabular}{clcccccccccc}
  \toprule
  & \multirow{2}{*}{Method}
  & \multicolumn{5}{c}{Elastic}
  & \multicolumn{5}{c}{Plasticine} \\
  \cmidrule(lr){3-7}\cmidrule(lr){8-12}
  &
  & Lemon & Orange & Peach & Strawberry & Mean
  & Bear & Dog & Koala & Shark & Mean \\
  \midrule
  \multirow{6}{*}{\rotatebox[origin=c]{90}{CD $\downarrow$}}
  & PAC-NeRF~\citep{li2023pacnerf}           & 0.00951 & 0.03838 & \third{0.01056} & \third{0.01067} & 0.01728 & \third{0.00700} & 0.01284 & 0.01044 & 0.00826 & 0.00963
  \\
  & Spring-Gaus~\citep{zhong2024springgaus} & 0.01145 & \third{0.01153} & 0.01081 & 0.01388 & \third{0.01192} & - & - & - & - & - \\
  & GIC~\citep{cai2024gic}                   & \second{0.00913} & \second{0.00980} & \second{0.00960} & \second{0.00976} & \second{0.00957} & \second{0.00538} &
  \second{0.00729} & \third{0.00826} & \second{0.00436} & \second{0.00632} \\
  & MASIV~\citep{zhao2025masiv}              & \third{0.00922} & 0.01890 & 0.01372 & 0.01269 & 0.01363 & 0.00765 & \third{0.01043} & 0.01004 & \third{0.00668} &
  \third{0.00870} \\
  & \method{} ($N_{\mathrm{obs}}=1$)
  & \best{0.00014} & \best{0.00015} & \best{0.00015} & \best{0.00015} & \best{0.00015}
  & \best{0.00011} & \best{0.00012} & \second{0.00014} & \best{0.00010} & \best{0.00012} \\
  & \textbf{\method{} ($N_{\mathrm{obs}}=4$)}
  & \best{0.00014} & \best{0.00015} & \best{0.00015} & \best{0.00015} & \best{0.00015}
  & \best{0.00011} & \best{0.00012} & \best{0.00013} & \best{0.00010} & \best{0.00012} \\
  \midrule
  \multirow{6}{*}{\rotatebox[origin=c]{90}{PSNR $\uparrow$}}
  & PAC-NeRF~\citep{li2023pacnerf}           & 25.97573 & 20.59523 & 22.83172 & 20.73918 & 22.53547 & 21.34170 & 21.59718 & 23.66508 & 20.03821 & 21.66054 \\
  & Spring-Gaus~\citep{zhong2024springgaus} & 22.85126 & 22.83038 & 23.21899 & 18.86677 & 21.94185 & - & - & - & - & - \\
  & GIC~\citep{cai2024gic}                   & \third{29.09721} & \third{25.59151} & \third{27.64939} & \third{24.12878} & \third{26.61672} & \third{22.39923} &
  \third{24.60879} & \third{25.11257} & \third{22.86936} & \third{23.74749} \\
  & MASIV~\citep{zhao2025masiv}              & 28.88689 & 22.27073 & 23.09122 & 19.15188 & 23.35018 & 21.28437 & 21.97174 & 22.69411 & 19.99248 & 21.48568 \\
  & \method{} ($N_{\mathrm{obs}}=1$)
  & \second{34.52685} & \second{34.05656} & \second{33.13544} & \second{33.49681} & \second{33.80392}
  & \second{29.89738} & \second{30.61890} & \second{29.97076} & \second{34.15588} & \second{31.16073} \\
  & \textbf{\method{} ($N_{\mathrm{obs}}=4$)}
  & \best{34.61661} & \best{34.40847} & \best{33.66363} & \best{35.88994} & \best{34.64466}
  & \best{30.20271} & \best{30.79593} & \best{30.93353} & \best{34.64114} & \best{31.64333} \\
  \midrule
  \multirow{6}{*}{\rotatebox[origin=c]{90}{SSIM $\uparrow$}}
  & PAC-NeRF~\citep{li2023pacnerf}           & 0.88880 & 0.81650 & 0.86962 & 0.66330 & 0.80955 & 0.66760 & 0.70794 & 0.70306 & 0.75600 & 0.70865 \\
  & Spring-Gaus~\citep{zhong2024springgaus} & 0.85645 & 0.83787 & 0.87466 & 0.62770 & 0.79917 & - & - & - & - & - \\
  & GIC~\citep{cai2024gic}                   & \third{0.92925} & \third{0.87327} & \third{0.93001} & \third{0.74197} & \third{0.86862} & \third{0.69673} & \third{0.75216}
  & \third{0.73677} & \third{0.82547} & \third{0.75278} \\
  & MASIV~\citep{zhao2025masiv}              & 0.92231 & 0.83601 & 0.87216 & 0.65594 & 0.82161 & 0.67355 & 0.72232 & 0.68724 & 0.77217 & 0.71382 \\
  & \method{} ($N_{\mathrm{obs}}=1$)
  & \second{0.99023} & \second{0.98481} & \second{0.98247} & \second{0.97372} & \second{0.98281}
  & \second{0.97925} & \second{0.97867} & \second{0.97782} & \second{0.98926} & \second{0.98125} \\
  & \textbf{\method{} ($N_{\mathrm{obs}}=4$)}
  & \best{0.99079} & \best{0.98627} & \best{0.98510} & \best{0.98838} & \best{0.98764}
  & \best{0.98026} & \best{0.97966} & \best{0.98279} & \best{0.99082} & \best{0.98338} \\
  \bottomrule
  \end{tabular}%
  }
  \end{table*}

\subsection{Prediction under Unseen Interactions}
\label{sec:future_prediction}

Direct field recovery tests consistency with ground truth.
We next test whether the recovered fields behave as intrinsic object properties by deploying them under interactions that were not observed during identification.

\paragraph{Cross-Interaction Prediction On Heterogeneous Fields.}
We test transfer of identified heterogeneous fields to unseen conditions.
The field is inferred from four observed interactions and then kept fixed during target-interaction simulation.
We consider three settings:
\emph{New Pose}, where the target orientation is unseen;
\emph{New Terrain}, where the target terrain is unseen; and
\emph{New Pose + New Terrain}, where both are unseen.
No target-interaction frames are used for identification or adaptation.
Table~\ref{tab:hetero_prediction} reports the results. Across all three unseen-interaction settings, the recovered heterogeneous fields maintain mean CD at or below $1.4\times10^{-4}$ and mean SSIM between $0.979$ and $0.984$, showing stable predictive behavior under changes in pose, terrain, or both.

\paragraph{Comparison With Prior System-Identification Methods.}
Since the compared homogeneous baselines cannot represent heterogeneous fields, we evaluate them on the homogeneous subset under New Pose + New Terrain. Table~\ref{tab:cross_method_prediction} shows that \method{} substantially outperforms prior methods across CD, PSNR, and SSIM for both material families. Using four observations gives the best overall image-space quality while retaining very low geometric error.

All methods are evaluated on the same held-out \emph{New Pose + New Terrain} interactions, with identified parameters fixed before target simulation.
For a controlled observation-matched comparison, PAC-NeRF, Spring-Gaus, GIC, MASIV, and \method{} ($N_{\mathrm{obs}}=1$) use one identification interaction.
We additionally report the full \method{} setting with $N_{\mathrm{obs}}=4$.
PAC-NeRF, GIC, and MASIV are evaluated on both material families, whereas Spring-Gaus is evaluated only on Elastic because its spring-mass formulation does not support Plasticine.
Baseline adaptation and the shared evaluation protocol are detailed in Supplementary Sec.~\ref{app:baseline_protocol}.
Table~\ref{tab:cross_method_prediction} also distinguishes the observation budgets: increasing ours from one to four observations raises mean PSNR from $33.80392$ to $34.64466$ for Elastic and from $31.16073$ to $31.64333$ for Plasticine, whereas the displayed mean CD is unchanged. Additional evidence improves rendered prediction quality here even when rounded geometric scores are already similar.

For heterogeneous fields, direct comparison with ground truth measures field accuracy, while spatial-field optimization tests the benefit of learned inference and a homogeneous mean-field approximation isolates the contribution of spatial variation. Table~\ref{tab:field_r2} reports field recovery. With 30 additional gradient updates, diffusion initialization achieves $R^2=0.8191/0.6319$ for Elastic/Plasticine, versus $0.2578/-0.6343$ for direct spatial-field optimization (Supplementary Sec.~\ref{app:initialization-comparison}). Replacing recovered fields by their spatial means reduces PSNR by 5.27/2.12 dB, demonstrating the value of spatial variation for prediction (Supplementary Sec.~\ref{app:baseline_protocol}).

\subsection{Ablation and Design Analysis}
\label{sec:ablations}

We ablate history sources, volumetric/deviatoric preprocessing, bulk--shear coordinates, hierarchical diffusion, interaction conditioning, DDIM sampling, and inference/refinement under controlled protocols (Supplementary Secs.~\ref{app:method-details} and~\ref{app:experimental-results}).

For Elastic/Plasticine, mixed simulator, reconstructed, and perturbed histories improve diffusion-only $R^2$ on reconstructed observations from $0.1763/0.0498$ to $0.6377/0.4618$, demonstrating robustness to benchmark reconstruction errors (Supplementary Sec.~\ref{app:history-source}). The DDIM ablation favors 25 steps before projection or gradient descent (Supplementary Sec.~\ref{app:method-34-35}).

Under the same online-time budget, diffusion inference provides a more accurate field than direct gradient descent, yielding a strong initialization. Subsequent differentiable MPM gradient descent uses observed-image physical gradients to refine that field, improving $R^2$ from $0.6377/0.4618$ to $0.8191/0.6319$ after 30 updates (Elastic/Plasticine; Supplementary Sec.~\ref{app:initialization-comparison}). With closely aligned width-256 architectures, deterministic regression yields test $R^2=-2.6715/-13.7060$, versus $0.6377/0.4618$ for diffusion inference (Supplementary Sec.~\ref{app:diffusion-vs-regression}).

For one observed interaction, two diffusion-inferred fields fit motion similarly (xyz RMSE $13.470$ vs.\ $13.384$ mm) but differ in their interior properties and unseen-interaction errors ($10.127$ vs.\ $15.794$ mm). The more accurate field reduces unseen-motion RMSE by $35.9\%$ (Supplementary Sec.~\ref{app:matched-motion-example}).

\section{Conclusion}
\label{sec:conclusion}

We presented \method{} to identify heterogeneous physical-property fields from multi-view interaction videos. It combines constitutively structured motion evidence, multi-interaction conditional diffusion, and differentiable MPM refinement to explain observed dynamics and predict responses under unseen interactions. Experiments on Elastic and Plasticine demonstrate field recovery on unseen geometries, improved accuracy and reduced ambiguity with additional interactions, and generalization to unseen poses and terrains. Evaluation is limited to synthetic multi-view observations, two known constitutive families, and specified scene configurations. Future work includes real-world data, broader materials, and faster refinement.

\section*{LLM Usage Statement}
LLM was used to assist with language editing and code debugging. The authors independently designed and validated the methodology, conducted the experiments, and verified the reported results and scientific claims. The authors take full responsibility for the content of this work.

{
    \small  
    \bibliographystyle{ieeenat_fullname}
    \bibliography{references}
}

\clearpage
\appendix
\section*{Supplementary Material}
\raggedbottom
\setlength{\textfloatsep}{8pt plus 2pt minus 2pt}
\setlength{\floatsep}{8pt plus 2pt minus 2pt}
\setlength{\intextsep}{8pt plus 2pt minus 2pt}
\section{Additional Method Details}

All ablation tables in Section~\ref{app:method-details} report the raw model-inference outputs; no subsequent gradient-based MPM gradient descent is applied. The overall pipeline of HeteroPhys is illustrated in Figure~\ref{fig:method overview}.

\label{app:method-details}

\subsection{Training Records, Supervision, and Inference Inputs}
\label{app:task-notation}

Each synthetic record $\mathcal X^{(m)}\in\mathcal D$ contains a material family $\chi$, an internal GT field, and $J$ interactions of the same object and field under different poses, terrains, and motions. Sampling the interior once at MPM spacing gives $N$ shared particle identities and consistent clean/image-derived history ordering. Scene geometry and kinematics are known inputs, not targets; simulator-native particles are reference points for evaluation.

GT is used for supervision, upper-bound diagnostics, and evaluation, not deployment. Inference reconstructs the canonical representation, particle support, trajectories, and deformation histories from calibrated multi-view RGB sequences $\mathcal I^{(j)}$, masks $\mathcal M^{(j)}$, cameras $\mathcal K^{(j)}$, and known conditions $\mathbf G^{(j)}$.

For $V$ calibrated views and $F$ frames, $\mathbf I_{v,f}^{(j)}\in\mathbb R^{h\times w\times3}$ and $\mathbf M_{v,f}^{(j)}\in\{0,1\}^{h\times w}$ are images and masks. The 28-dimensional scene condition $\mathbf G^{(j)}$ comprises a two-entry family code, six density/solver, ten gravity/pose, and ten initial-motion/contact values; it contains no material parameters. The code is retained for compatibility; $\chi$ selects the constitutive model and output dimension. Scalar $G$ denotes shear modulus.

\subsection{Observation-History Construction}
\label{app:method-32}

\subsubsection{Canonical reconstruction and support construction}

$\operatorname{ConstructParticles}$ forms $(\mathcal Q_{\rm can},\mathbf X_{\rm can})$ from calibrated sequences and masks. Initial views of an observed reference interaction $j_{\rm ref}\in\mathcal J$ initialize canonical appearance; known rigid transforms align other interactions, whose full sequences recover motion. The Gaussian state~\cite{kerbl20233d} stores centers, appearance, opacities, scales, and rotations; sampling its enclosed volume at spacing $\Delta x_{\rm mpm}$ yields $\mathbf X_{\rm can}$.

Adam~\cite{kingma2015adam} optimizes each object for 20,000 updates with
\begin{equation}
\text{\begin{adjustbox}{max width=\dimexpr\columnwidth-3em\relax}
$\displaystyle \mathcal L_{\mathrm{ConstructParticles}}
=
0.8\|\mathcal R-\mathbf I\|_1
+
0.2[1-\operatorname{SSIM}(\mathcal R,\mathbf I)].$
\end{adjustbox}}
\end{equation}
We downsample images by a factor of four and sample one calibrated view per update. The representation uses degree-3 spherical harmonics, random-background augmentation, and standard 3DGS densification. Learning rates for centers, scales, opacity, rotation, DC SH, and remaining SH coefficients are respectively $1.6\!\times\!10^{-4}$, $5\!\times\!10^{-3}$, $5\!\times\!10^{-2}$, $10^{-3}$, $2.5\!\times\!10^{-3}$, and $1.25\!\times\!10^{-4}$.

The known transforms determine frame-zero locations of the shared internal particles. Synthetic simulator trajectories and properties supply clean histories and supervision; evaluation interpolates the recovered field to simulator-native particles. The reference reconstruction reaches PSNR~\cite{wang2009mse} $39.817$, SSIM~\cite{wang2004ssim} $0.9985$, and LPIPS~\cite{zhang2018lpips} $0.005$.

\subsubsection{Correspondence-preserving tracking}

For each interaction, the dynamic Gaussian front end~\cite{luiten2024dynamic} produces a filled continuum point set at every observed frame. The fitted field is the continuous position--time MLP implemented by \texttt{TemporalDeformationField}. Let $\bar{\mathbf x}_i=(\mathbf x_{i,0}-\mathbf c)/s$, where $\mathbf c$ is the canonical-position mean and $s=\max_i\|\mathbf x_{i,0}-\mathbf c\|_\infty$. With $\boldsymbol\omega=(1,2,4)$,
\begin{equation}
\text{\begin{adjustbox}{max width=\dimexpr\columnwidth-3em\relax}
$\displaystyle \mathbf x_{i}(t)=\mathbf x_{i,0}+ts\,D_\phi\!\left([\bar{\mathbf x}_i,t,\sin(\pi t\boldsymbol\omega),\cos(\pi t\boldsymbol\omega)]\right).$
\end{adjustbox}}
\label{eq:app-track-binding}
\end{equation}
$D_\phi:\mathbb R^{10}\to\mathbb R^3$ is a four-layer MLP with hidden width 128 and SiLU activations; its last layer is zero-initialized. Multiplication by $t$ anchors frame zero exactly and preserves row identity. The field is fitted using a symmetric squared Chamfer objective~\cite{fan2017pointset}. When a visual indexed field is available, a smooth-$L_1$ displacement prior and a frame-zero kNN consistency term regularize the fit without reassigning particle identities.

The default tracking optimization uses 10,000 Adam updates, one nonzero frame per update, and a learning rate decaying from $1.6\times10^{-4}$ to $1.6\times10^{-6}$. The lowest-validation-Chamfer state is retained. Appearance, Gaussian scale, and Gaussian rotation remain part of the visual reconstruction but are not packed into the physical history.

\subsubsection{Local deformation estimation}

For every frame-zero particle, we query 32 neighbors and fit a Gaussian-weighted local affine map:
\begin{equation}
\text{\begin{adjustbox}{max width=\dimexpr\columnwidth-3em\relax}
$\displaystyle \begin{aligned}
\mathcal N_i&=\operatorname{KNN}_{32}(\mathbf X_i),\qquad
\widehat{\mathbf F}_{i,f}=\operatorname{WLS}_{\mathcal N_i}
(\mathbf x_{\ell,f}\simeq\mathbf F\mathbf X_\ell+\mathbf b),\\
\boldsymbol\Sigma_{i,f}^{(j)}&=
\sigma^2\widehat{\mathbf F}_{i,f}^{(j)}(\widehat{\mathbf F}_{i,f}^{(j)})^{\top},
\qquad \sigma=\tfrac12\Delta x_{\rm mpm}.
\end{aligned}$
\end{adjustbox}}
\label{eq:app-cov}
\end{equation}
Weights are normalized, coordinates are centered, and a relative $10^{-4}$ Tikhonov ridge toward $\mathbf I_3$ is used. The shared $\sigma=\Delta x_{\rm mpm}/2$ matches the particle ellipsoid scale used by the extraction and covariance-audit procedure; there is no learned or per-particle $\sigma_i$. Tracking and neighborhood covariance fitting are evaluated only on object rows. Fixed-scene history channels are filled directly from the known scene kinematics and retain the shared canonical row order. The packed symmetric order is $xx,xy,xz,yy,yz,zz$. We treat $\boldsymbol\Sigma$ as a deterministic local deformation descriptor derived from tracked positions rather than as an independent observation.

\subsubsection{Temporal differencing and packing}

Velocities are computed as $\mathbf V_{\mathrm{obs}}^{(j)}=\Delta_f\mathbf X_{\mathrm{obs}}^{(j)}$. The raw covariance descriptor is converted into the volumetric and deviatoric quantities defined in Section~\ref{app:cov-prep}. Each final particle--frame row is
\begin{equation}
\text{\begin{adjustbox}{max width=\dimexpr\columnwidth-3em\relax}
$\displaystyle \mathbf h_{i,f}^{(j)}=
[\mathbf x_{i,f}^{(j)},\mathbf v_{i,f}^{(j)},\delta_{i,f}^{(j)},\Delta_f\delta_{i,f}^{(j)},|\delta_{i,f}^{(j)}|,\mathbf d_{i,f}^{(j)}]\in\mathbb R^{12}.$
\end{adjustbox}}
\end{equation}
Stacking particles and frames yields $\mathbf H_{\mathrm{obs}}^{(j)}\in\mathbb R^{N\times F\times12}$. Thus $\operatorname{ExtractMotion}$ uses $(\mathcal Q_{\rm can},\mathbf X_{\rm can})$ to recover the interaction-specific trajectories internally and returns the processed history $\mathbf H_{\mathrm{obs}}^{(j)}$ appearing in the main text; the intermediate frame-zero state is not an additional output of the operator.
\subsection{History-Source Selection and Structured Corruption}
\label{app:history-source}

For each interaction,
$c_H^{(j)}\sim\operatorname{Categorical}(0.60,0.25,0.15)$
selects among $\mathbf H_{\mathrm{gt}}^{(j)}$, $\mathbf H_{\mathrm{obs}}^{(j)}$, and a structured corruption $\mathbf H_{\mathrm{dam}}^{(j)}$. GT provides clean physical evidence, OBS follows the deployed visual pipeline, and damaged GT exposes the model to controlled observation shift. Damage is applied only to object rows. A dose $d\sim\mathcal U(0.3,1.0)$ multiplies the material-specific OBS--GT envelope, and the corruption composition applies all active damage blocks.

For position, trilinearly interpolated Gaussian grid fields $g_k(\mathbf x_i)$ are combined with an AR(1) temporal factor $a_f=0.99a_{f-1}+\sqrt{1-0.99^2}\,\xi_f$:
\begin{equation}
\text{\begin{adjustbox}{max width=\dimexpr\columnwidth-3em\relax}
$\displaystyle \Delta\mathbf x_{i,f}=c\,d\,[g_1(\mathbf x_i),g_2(\mathbf x_i),g_3(\mathbf x_i)]a_f,
\qquad
\sqrt{\mathbb E_{i,f}\|\Delta\mathbf x_{i,f}\|_2^2}=d\,r_x\Delta x_{\rm mpm},$
\end{adjustbox}}
\end{equation}
where the final normalization fixes the realized RMS dose. Velocity receives temporally moving-average-smoothed Gaussian noise, renormalized to RMS $d r_v$. A positive lognormal factor $\exp(d r_\Sigma\xi_{i,f})$ multiplies all six entries of each particle--frame covariance, thereby preserving positive definiteness. Elastic uses $(r_x,r_v,r_\Sigma,L_x)=(3.40,2.96\,{\rm m/s},1.3,20)$; Plasticine uses $(4.65,4.05\,{\rm m/s},2.0,12)$, with $L_x$ measured in particle spacings.

\begin{table}[!htbp]
\centering
\scriptsize
\caption{History-source ablation, reported separately by material.}
\label{tab:ablation-history-source}
\vspace{-2ex}
\begin{adjustbox}{max width=\linewidth}
\begin{tabular}{llcccc}
\toprule
\multirow{2}{*}{Schedule}
& \multirow{2}{*}{Input}
& \multicolumn{2}{c}{Elastic}
& \multicolumn{2}{c}{Plasticine} \\
\cmidrule(lr){3-4}\cmidrule(lr){5-6}
& & $R^2\uparrow$ & $r\uparrow$
& $R^2\uparrow$ & $r\uparrow$ \\
\midrule
GT-only   & GT  & 0.8689 & 0.9902 & 0.6100 & 0.8919 \\
scheduled & GT  & 0.7151 & 0.9435 & 0.5953 & 0.9192 \\
GT-only   & OBS & 0.1763 & 0.8551 & 0.0498 & 0.9295 \\
scheduled & OBS & 0.6377 & 0.8601 & 0.4618 & 0.8190 \\
\bottomrule
\end{tabular}
\end{adjustbox}
\end{table}

Table~\ref{tab:ablation-history-source} shows that mixed histories improve OBS $R^2$ by $0.4614$ for Elastic and $0.4120$ for Plasticine, at the cost of lower clean-GT scores. Pearson correlation does not improve uniformly; this comparison measures robustness to reconstruction errors in the synthetic benchmark, not real-video validation.

\subsection{Volumetric and Deviatoric History Preprocessing}
\label{app:cov-prep}

The six raw covariance entries mix reference scale, rotation, volume change, and deviatoric stretch. Within $\operatorname{ExtractMotion}$, the raw covariance descriptor is converted before spatial pooling according to
\begin{equation}
\text{\begin{adjustbox}{max width=\dimexpr\columnwidth-3em\relax}
$\displaystyle \begin{aligned}
\mathbf A_{i,f}&=\boldsymbol\Sigma_{i,0}^{-1/2}\boldsymbol\Sigma_{i,f}\boldsymbol\Sigma_{i,0}^{-1/2},\qquad
\mathbf r_{i,f}=\tfrac12\log\boldsymbol\lambda(\mathbf A_{i,f}),\\
\delta_{i,f}&=\mathbf1_3^\top\mathbf r_{i,f},\qquad
\mathbf d_{i,f}=\mathbf r_{i,f}-\tfrac13\delta_{i,f}\mathbf1_3.
\end{aligned}$
\end{adjustbox}}
\label{eq:app-prep}
\end{equation}
The six covariance channels are replaced by $[\delta,\Delta_f\delta,|\delta|,\mathbf d]$. Implementation symmetrizes $\mathbf A_{i,f}$, floors eigenvalues at $10^{-10}$ before inverse-square-root/log operations, and sorts them to fix the deviatoric-slot convention. $\Delta_f\delta$ is a backward difference using the frame duration in $\mathbf G^{(j)}$ and is zero at the initial frame.

Table~\ref{tab:ablation-covariance} shows negative $R^2$ for raw covariance inputs and positive $R^2$ with preprocessing under both GT and OBS. Separating volumetric and deviatoric deformation exposes constitutively relevant evidence.

\begin{table}[!htbp]
\centering
\scriptsize
\caption{Raw versus physically preprocessed local-deformation evidence.}
\label{tab:ablation-covariance}
\vspace{-2ex}
\begin{adjustbox}{max width=\linewidth}
\begin{tabular}{llcccc}
\toprule
\multirow{2}{*}{Representation}
& \multirow{2}{*}{Input}
& \multicolumn{2}{c}{Elastic}
& \multicolumn{2}{c}{Plasticine} \\
\cmidrule(lr){3-4}\cmidrule(lr){5-6}
& & $R^2\uparrow$ & $r\uparrow$
  & $R^2\uparrow$ & $r\uparrow$ \\
\midrule
raw
& GT
& -0.3628 & 0.6777
& -0.8907 & 0.5019 \\

preprocessed
& GT
& 0.7151 & 0.9435
& 0.5953 & 0.9192 \\

raw
& OBS
& -0.8581 & 0.5902
& -1.0003 & 0.4922 \\

preprocessed
& OBS
& 0.6377 & 0.8601
& 0.4618 & 0.8190 \\

\bottomrule
\end{tabular}
\end{adjustbox}
\end{table}

\subsection{Bulk--Shear Property Coordinates}
\label{app:coordinates}

For isotropic MPM,
\begin{equation}
\text{\begin{adjustbox}{max width=\dimexpr\columnwidth-3em\relax}
$\displaystyle K=\frac{E}{3(1-2\nu)},\qquad
G=\frac{E}{2(1+\nu)},\qquad
\gamma_y=\frac{\tau_y}{2G}.$
\end{adjustbox}}
\label{eq:app-enu-to-gk}
\end{equation}
The Elastic branch uses the compressible isotropic elastic update defined by $K$ and $G$. For Plasticine, $\tau_y$ enters the dataset-compatible inviscid von Mises return map. Let $\mathbf e=\log\mathbf U$ denote Hencky strain and $\mathbf e_{\mathrm{dev}}=\mathbf e-\tfrac13\operatorname{tr}(\mathbf e)\mathbf I$. Yielding occurs when
\begin{equation}
\text{\begin{adjustbox}{max width=\dimexpr\columnwidth-3em\relax}
$\displaystyle \left\|2G\mathbf e_{\mathrm{dev}}^{\mathrm{trial}}\right\|_F
>
\sqrt{\tfrac23}\,\tau_y
\quad\Longleftrightarrow\quad
\left\|\mathbf e_{\mathrm{dev}}^{\mathrm{trial}}\right\|_F
>
\sqrt{\tfrac23}\,\gamma_y.$
\end{adjustbox}}
\label{eq:app-plastic-yield}
\end{equation}
The deviatoric Hencky strain is projected radially to the von Mises surface while the volumetric component is preserved. There is no hardening parameter in this constitutive law.

For positive coordinate bounds $\mathbf u_{\chi,\min},\mathbf u_{\chi,\max}$, fixed training center $\mathbf c_\chi$, and positive gain $\mathbf a_\chi$, calibration is
\begin{equation}
\text{\begin{adjustbox}{max width=\dimexpr\columnwidth-3em\relax}
$\displaystyle \mathbf b_i
=
2\frac{\log\mathbf u_i-\log\mathbf u_{\chi,\min}}
{\log(\mathbf u_{\chi,\max}/\mathbf u_{\chi,\min})}
-\mathbf1_{d_\chi},
\qquad
\mathbf z_i=(\mathbf b_i-\mathbf c_\chi)\odot\mathbf a_\chi.$
\end{adjustbox}}
\label{eq:app-coord-calibration}
\end{equation}
A predicted row is inverse-calibrated as
\begin{equation}
\text{\begin{adjustbox}{max width=\dimexpr\columnwidth-3em\relax}
$\displaystyle \widehat{\mathbf u}_i
=
\exp\!\left(
\log\mathbf u_{\chi,\min}
+
\tfrac12
(\widehat{\mathbf z}_i\oslash\mathbf a_\chi+\mathbf c_\chi+\mathbf1_{d_\chi})
\odot
\log(\mathbf u_{\chi,\max}\oslash\mathbf u_{\chi,\min})
\right),$
\end{adjustbox}}
\label{eq:app-coord-inverse}
\end{equation}
followed by
\begin{equation}
\text{\begin{adjustbox}{max width=\dimexpr\columnwidth-3em\relax}
$\displaystyle E=\frac{9KG}{3K+G},
\qquad
\nu=\frac{3K-2G}{2(3K+G)},
\qquad
\tau_y=2G\gamma_y.$
\end{adjustbox}}
\label{eq:app-gk-to-enu}
\end{equation}
For the reported checkpoint, the fixed channel calibration in Eq.~\eqref{eq:app-coord-calibration} uses
$\mathbf c_\chi=(-0.0790734,\ 0.0180901)$ and
$\mathbf a_\chi=(2.0230255,\ 1.4475935)$ for Elastic.
For Plasticine, it uses
$\mathbf c_\chi=(-0.1508312,\ -0.0823897,\ 0.0717040)$ and
$\mathbf a_\chi=(3.1842401,\ 2.4678462,\ 3.0563781)$.

The benchmark feasibility boxes are $E\in[2\times10^4,6\times10^5]$ Pa and $\nu\in[0.15,0.38]$ for Elastic, and $E\in[1.5\times10^4,4\times10^5]$ Pa, $\nu\in[0.15,0.38]$, and $\tau_y\in[5\times10^2,1.5\times10^4]$ Pa for Plasticine. These material bounds define $\Omega_\chi$; the corresponding positive $(K,G,\gamma_y)$ endpoints define $\mathbf u_{\chi,\min}$ and $\mathbf u_{\chi,\max}$ analytically.
The main-text symbols denote the decoded object-particle field. The inverse calibration is implemented at the output of the finest diffusion stage, so the resulting field is denoted directly by $\mathbf P_{\rm pred}=\widehat{\mathbf Z}_0^{(\mathrm{fine})}$ there. Fixed scene properties belong to the known solver configuration and are inserted only when an MPM rollout is assembled; they are neither diffusion outputs nor field-evaluation targets.

\begin{table}[!htbp]
\centering
\scriptsize
\caption{Property-coordinate ablation evaluated in both coordinate systems.}
\label{tab:ablation-coordinates}
\vspace{-2ex}
\begin{adjustbox}{max width=\linewidth}
\begin{tabular}{lllcccc}
\toprule
\multirow{2}{*}{Train coord.}
& \multirow{2}{*}{Input}
& \multirow{2}{*}{Eval. coord.}
& \multicolumn{2}{c}{Elastic}
& \multicolumn{2}{c}{Plasticine} \\
\cmidrule(lr){4-5}\cmidrule(lr){6-7}
& & & $R^2\uparrow$ & $r\uparrow$
    & $R^2\uparrow$ & $r\uparrow$ \\
\midrule
\multirow{4}{*}{$E\nu$}
& \multirow{2}{*}{GT}
& $E\nu$ & $-4.0748$ & $0.4115$ & $-8.6696$ & $0.5209$ \\
& & $KG$  & $0.2613$ & $0.5418$ & $0.2330$ & $0.7898$ \\
& \multirow{2}{*}{OBS}
& $E\nu$ & $-5.0764$ & $0.3388$ & $-7.1131$ & $0.4842$ \\
& & $KG$  & $0.0567$ & $0.4142$ &$-0.2441$ & $0.7494$ \\
\midrule
\multirow{4}{*}{$KG$}
& \multirow{2}{*}{GT}
& $E\nu$ & $0.2330$ & $0.6850$ & $-0.0629$ & $0.3299$ \\
& & $KG$  & $0.7151$ & $0.9435$ & $0.5953$ & $0.9192$ \\
& \multirow{2}{*}{OBS}
& $E\nu$ & $0.4084$ & $0.7474$ & $-0.8887$ & $0.5587$ \\
& & $KG$  & $0.6377$ & $0.8601$ & $0.4618$ & $0.8190$ \\
\bottomrule
\end{tabular}
\end{adjustbox}
\end{table}

\begin{figure}[!htbp]
    \centering
    \includegraphics[width=0.92\linewidth]{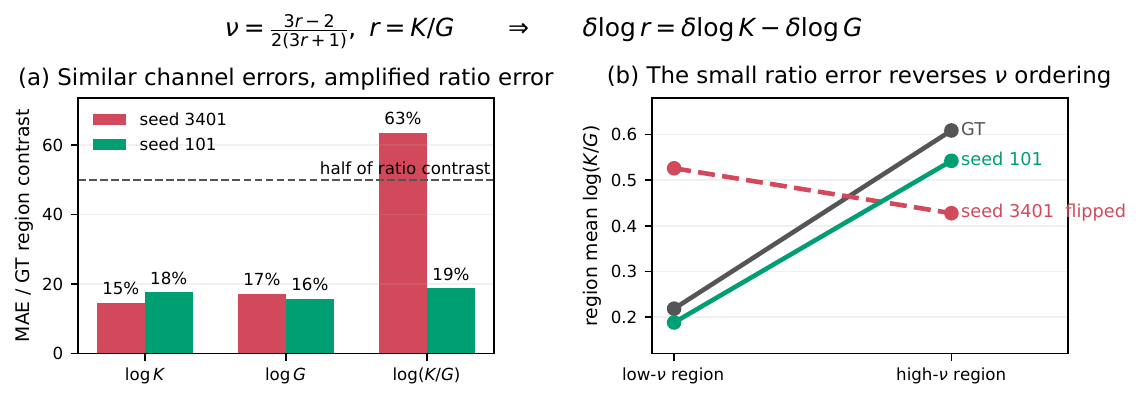}
    \caption{Sensitivity of Poisson's ratio to small errors in bulk--shear coordinates.}
    \label{fig:enu-sensitivity-a}
\end{figure}

\begin{figure}[!htbp]
    \centering
    \includegraphics[width=0.92\linewidth]{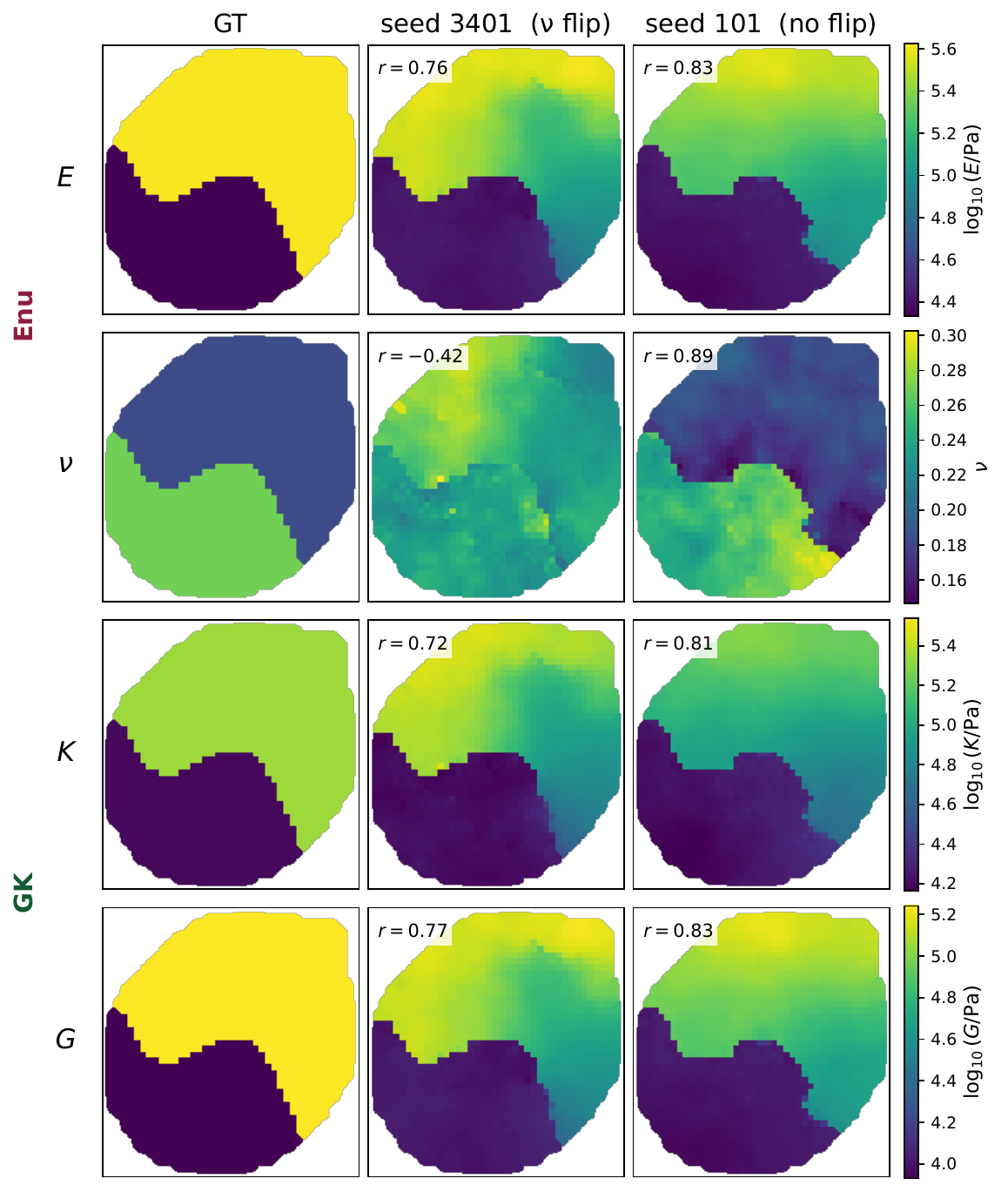}
    \caption{Coordinate-dependent recovery of Elastic fields.}
    \label{fig:enu-sensitivity-b}
\end{figure}

\begin{figure}[!htbp]
    \centering
    \includegraphics[width=0.92\linewidth]{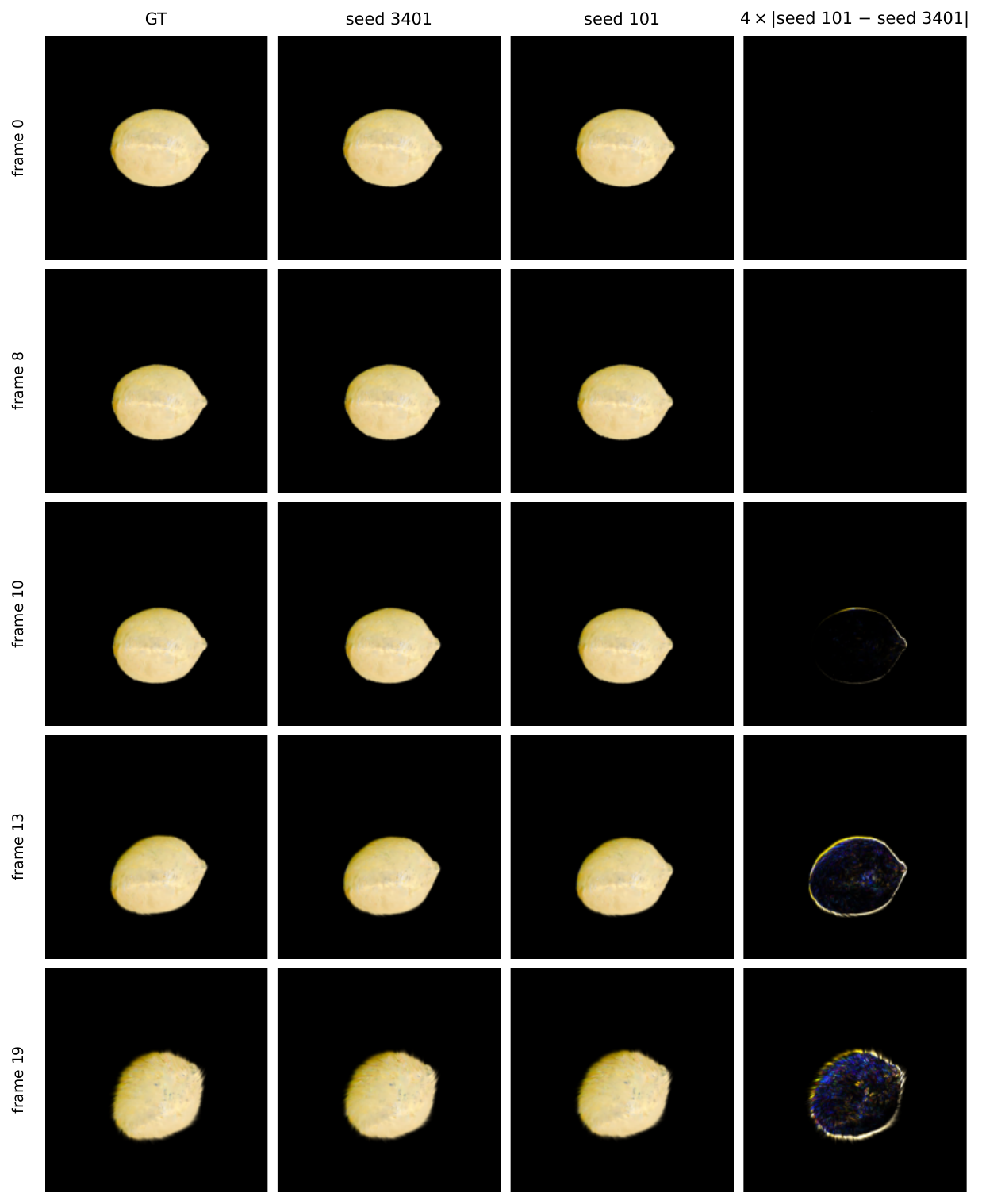}
    \caption{Propagation of material-field errors to MPM rollouts.}
    \label{fig:enu-sensitivity-c}
\end{figure}

Table~\ref{tab:ablation-coordinates} shows that learning in the constitutively aligned $KG$ coordinates provides more reliable recovery for both materials under both GT and OBS inputs, whereas directly learning $E\nu$ is substantially less stable. This supports using bulk--shear variables as the primary identification coordinates, since they separate the volumetric and deviatoric responses of the constitutive model. Moreover, since
$\mathrm d\nu=[9G\,\mathrm dK-9K\,\mathrm dG]/[2(3K+G)^2]$,
small relative errors in the recovered $K/G$ ratio can be amplified after conversion to $\nu$, explaining the lower stability of the decoded conventional parameters. Figures~\ref{fig:enu-sensitivity-a}--\ref{fig:enu-sensitivity-c} further illustrate this effect: small errors in the recovered $K/G$ ratio can reverse the spatial ordering of $\nu$, while the resulting field differences propagate through MPM rollouts over time.

Figures~\ref{fig:enu-sensitivity-a}--\ref{fig:enu-sensitivity-c} connect ratio error, $\nu$ ordering, and dynamics. The two predictions have similar individual log-modulus errors, but log-ratio errors equal $63\%$ and $19\%$ of GT region contrast; the larger reverses $\nu$ ordering. Seed 3401 retains positive $K/G$ correlations but gives $r=-0.42$ for $\nu$, versus $r=0.89$ for seed 101. \textbf{Their fixed-field Elastic rollouts remain visually similar overall despite different $\nu$ scores}; post-contact differences are visible in the $4\times$ images, particularly at later frames. The example does not establish trajectory accuracy for every parameter or material.

\paragraph{Equivalent physical fields versus coordinate-dependent scores.}
\label{app:coordinate-equivalence}
The conversion in Eq.~\eqref{eq:app-gk-to-enu} is deterministic and invertible on the positive bulk--shear domain. Thus $E$, $\nu$, and $\tau_y$ are calculated directly from the recovered $K$, $G$, and $\gamma_y$; they are not additional independently predicted properties. \textbf{The $KG\gamma_y$ and $E\nu\tau_y$ coordinates describe the same recovered constitutive field: conversion changes neither the material nor its simulated physical response.} Numerically, an $E\nu\tau\to KG\gamma\to E\nu\tau$ round trip on the fields corresponding to Tables~\ref{tab:elastic_parameter_r2}--\ref{tab:decoded_parameter_mae} has maximum relative errors $1.30\times10^{-15}$ for $E$ and $1.59\times10^{-15}$ for $\tau_y$, and maximum absolute error $5.55\times10^{-16}$ for $\nu$.

The coordinate ablation tests learnability, whereas parameter-wise analysis scores the same recovered field after conversion. At fixed $E\nu$ evaluation (Table~\ref{tab:ablation-coordinates}), training in $KG$ rather than $E\nu$ improves $R^2$ from $-4.0748/-5.0764$ to $0.2330/0.4084$ for Elastic GT/OBS and from $-8.6696/-7.1131$ to $-0.0629/-0.8887$ for Plasticine. \textbf{Strong $KG$ scores can coexist with lower $E\nu$ scores for the same field}: conversion combines channel errors and changes target variance. A low decoded score measures error relative to that parameter's variation; Section~\ref{app:decoded-error-analysis} analyzes the same fields.
\subsection{Multi-Resolution Representation and Residual Diffusion}
\label{app:resolution}

\subsubsection{Canonical spatial pooling}

$\operatorname{Pool}_s$ is the internal deterministic voxel partition used to construct resolution $s$. Let $\mathbf p_i\in\mathbb R^3$ denote canonical internal-particle coordinates. With the bounding box of the canonical support,
\begin{equation}
\text{\begin{adjustbox}{max width=\dimexpr\columnwidth-3em\relax}
$\displaystyle \mathbf v_i^{(s)}=\min\!\left(r_s-1,\left\lfloor r_s\frac{\mathbf p_i-\mathbf p_{\min}}{\max(\mathbf p_{\max}-\mathbf p_{\min},\varepsilon)}\right\rfloor\right),
 \qquad g_s(i)=\mathbf v_i^{(s)}.$
\end{adjustbox}}
\label{eq:app-voxel-groups}
\end{equation}
We use $r_{\rm coarse}=6$, $r_{\rm medium}=18$, and singleton groups at the fine scale. If row $k$ corresponds to group $\mathcal G_k^{(s)}$, the averaging matrix is
\begin{equation}
\text{\begin{adjustbox}{max width=\dimexpr\columnwidth-3em\relax}
$\displaystyle \begin{aligned}
(\mathbf W_s)_{ki}&=\frac{\mathbb 1[i\in\mathcal G_k^{(s)}]}{|\mathcal G_k^{(s)}|},
&\mathbf X_{\mathrm{can}}^{(s)}&=\mathbf W_s\mathbf X_{\mathrm{can}},\\
\mathbf Z_0^{(s)}&=\mathbf W_s\mathbf Z_0,
&\mathbf H_{\mathrm{obs}}^{(j,s)}&=\mathbf W_s\mathbf H_{\mathrm{obs}}^{(j)}.
\end{aligned}$
\end{adjustbox}}
\label{eq:app-pool-matrix}
\end{equation}
Targets at every scale are pooled independently from the full-resolution field rather than recursively from a parent prediction.

\begin{table}[!htbp]
\centering
\scriptsize
\caption{Single-resolution versus multi-resolution cascade.}
\label{tab:ablation-resolution}
\vspace{-2ex}
\begin{adjustbox}{max width=\linewidth}
\begin{tabular}{llcccc}
\toprule
\multirow{2}{*}{Structure}
& \multirow{2}{*}{Input}
& \multicolumn{2}{c}{Elastic}
& \multicolumn{2}{c}{Plasticine} \\
\cmidrule(lr){3-4}\cmidrule(lr){5-6}
& & $R^2\uparrow$ & $r\uparrow$
  & $R^2\uparrow$ & $r\uparrow$ \\
\midrule
single-fine      & GT  & $0.6586$ & $0.8178$ & $0.4543$ & $0.8186$ \\
multi-resolution & GT  & $0.7151$ & $0.9435$ & $0.5953$ & $0.9192$ \\
single-fine      & OBS & $0.4474$ & $0.6701$ & $0.2935$ & $0.7110$ \\
multi-resolution & OBS & $0.6377$ & $0.8601$ & $0.4618$ & $0.8190$ \\
\bottomrule
\end{tabular}
\end{adjustbox}
\end{table}

Table~\ref{tab:ablation-resolution} shows that multi-resolution inference improves OBS $R^2$ from $0.4474$ to $0.6377$ for Elastic and from $0.2935$ to $0.4618$ for Plasticine; it also outperforms the single-fine model on GT inputs.

\subsubsection{Parent construction and diffusion schedule}
\label{app:method-34}

For child stage $s$, draw
$c_{\mathrm{par}}\sim\operatorname{Categorical}(\boldsymbol\pi_{\mathrm{par}})$.
The parent is
\begin{equation}
\text{\begin{adjustbox}{max width=\dimexpr\columnwidth-3em\relax}
$\displaystyle (\mathbf Z_{\mathrm{par}}^{(s^-)},q^{(s)})
=
\begin{cases}
(\mathbf Z_0^{(s^-)},0),
& c_{\mathrm{par}}=\mathrm{gt},\\
(\mathbf Z_0^{(s^-)}
+\sigma_{\mathrm{par}}\boldsymbol\zeta,
 \sigma_{\mathrm{par}}),
& c_{\mathrm{par}}=\mathrm{pert},\\
(\operatorname{stopgrad}(\widehat{\mathbf Z}_0^{(s^-)}),1),
& c_{\mathrm{par}}=\mathrm{pred},
\end{cases}$
\end{adjustbox}}
\label{eq:app-parent}
\end{equation}
where $\boldsymbol\pi_{\mathrm{par}}=(0.15,0.25,0.60)$ and $\sigma_{\mathrm{par}}=0.41$. The scalar $q^{(s)}$ records how the parent was constructed; it is not a confidence estimate.

Parent-to-child interpolation uses at most eight inverse-distance-weighted neighbors:
\begin{equation}
\text{\begin{adjustbox}{max width=\dimexpr\columnwidth-3em\relax}
$\displaystyle (\mathbf Z_{\mathrm{par}}^{(s)})_i
=
\sum_{p\in\mathcal N_i}
\omega_{ip}
(\mathbf Z_{\mathrm{par}}^{(s^-)})_p,
\qquad
\omega_{ip}
=
\frac{\max(d_{ip},\varepsilon)^{-1}}
{\sum_{p'\in\mathcal N_i}\max(d_{ip'},\varepsilon)^{-1}}.$
\end{adjustbox}}
\label{eq:app-parent-interp}
\end{equation}
The base diffusion process has $T=1000$ steps, linearly spaced $\beta_t$ from $10^{-4}$ to $2\times10^{-2}$, and zero-terminal-SNR rescaling~\cite{lin2024noiseschedules}. Timesteps are sampled uniformly and
\begin{equation}
\text{\begin{adjustbox}{max width=\dimexpr\columnwidth-3em\relax}
$\displaystyle w(t)=\max(1-\bar\alpha_t,0.1).$
\end{adjustbox}}
\label{eq:app-time-weight}
\end{equation}
We use $w_{\rm coarse}=w_{\rm medium}=w_{\rm fine}=1$.

\subsection{Multi-Interaction Fusion}
\label{app:multiscene}

$\operatorname{Fuse}_s$ applies shared history, global-condition, and canonical-coordinate encoders to every interaction. Let their width-$D$ outputs be $\mathbf U_{H,i}^{(j,s)}$, $\mathbf U_{G,i}^{(j,s)}$, and $\mathbf U_{X,i}^{(j,s)}$. A residual adapter forms
\begin{equation}
\text{\begin{adjustbox}{max width=\dimexpr\columnwidth-3em\relax}
$\displaystyle \begin{aligned}
\mathbf R_i^{(j,s)}
 =
 \mathbf U_{H,i}^{(j,s)}
 +
 0.25\,f_{\rm adapt}
 ([\mathbf U_{H,i}^{(j,s)},
   \mathbf U_{G,i}^{(j,s)},
 \mathbf U_{X,i}^{(j,s)}]),\\
 a_i^{(j,s)}
 =
 f_{\rm score}(\mathbf R_i^{(j,s)}).
\end{aligned}$
\end{adjustbox}}
\label{eq:app-fuse-score}
\end{equation}
Scores are normalized only across interactions:
\begin{equation}
\text{\begin{adjustbox}{max width=\dimexpr\columnwidth-3em\relax}
$\displaystyle \begin{aligned}
w_i^{(j,s)}
&=
\frac{\exp a_i^{(j,s)}}
{\sum_{j'\in\mathcal J}\exp a_i^{(j',s)}},\\
\mathbf U_i^{(s)}
&=
\sum_{j\in\mathcal J}
w_i^{(j,s)}\mathbf R_i^{(j,s)},\\
\mathbf E_i^{(s)}
&=
\sum_{j\in\mathcal J}
w_i^{(j,s)}\mathbf E_i^{(j,s)},\\
\overline{\mathbf H}_i^{(s)}
&=
\sum_{j\in\mathcal J}
w_i^{(j,s)}\widetilde{\mathbf H}_i^{(j,s)},\\
\overline{\mathbf G}_i^{(s)}
&=
\sum_{j\in\mathcal J}
w_i^{(j,s)}\mathbf G^{(j)}.
\end{aligned}$
\end{adjustbox}}
\label{eq:app-fuse}
\end{equation}
Thus $\overline{\mathbf H}^{(s)}\in\mathbb R^{N_s\times F\times12}$ and $\overline{\mathbf G}^{(s)}\in\mathbb R^{N_s\times28}$ are particle-wise weighted summaries using the same normalized interaction weights as the fused features. We use $D=256$ and evidence width $D_e=64$. The score head is LayerNorm--$256\!\to\!64\!\to\!1$, and the adapter uses widths $(3D,D,D)$. The resulting aggregation is permutation invariant to interaction order.

\subsection{Denoiser Architecture and Constitutive Evidence Routing}
\label{app:pt-routing}
\label{app:denoiser-routing}

At each resolution, the $\chi$-specific denoiser consumes the noisy residual, fused condition, diffusion time, and, for non-coarse levels, the interpolated parent field. A Point Transformer~\cite{zhao2021pointtransformer} encoder--decoder models local particle interactions, with a global-attention bottleneck providing object-level context. The elastic model predicts two property channels and the plastic model predicts three, consistently with the dimensions specified in the main text. The three external cascade stages share the same architecture but not parameters.

History evidence is partitioned into volume, deviatoric, position, and velocity groups. Each group has absolute-history and first-frame-relative branches and produces learned temporal summaries. Volume and deviatoric evidence contribute three tokens each; position and velocity contribute six motion tokens in total, giving $L_e=12$. Table~\ref{tab:architecture-spec} summarizes the condition encoder and denoiser architecture at each resolution.

\begin{table}[!htbp]
\centering\scriptsize
\caption{Condition encoder and denoiser configuration.}
\label{tab:architecture-spec}
\vspace{-2ex}
\begin{adjustbox}{max width=\linewidth}
\begin{tabular}{p{0.25\linewidth}p{0.67\linewidth}}
\toprule
Component & Configuration \\
\midrule
Feature widths & Shared width $D=256$; evidence width $D_e=64$; $L_e=12$ tokens \\
History branches & Volume, deviatoric, position, and velocity; absolute and first-frame-relative two-layer MLPs ($c\to64\to64$) \\
Temporal encoder & Frame fusion to 256; two-layer GRU; two single-head temporal self-attention blocks; learned temporal pooling \\
Known-condition encoders & 28D global condition and canonical coordinates mapped by two-layer width-256 MLPs; four Fourier frequency bands for coordinates \\
Diffusion condition & Sinusoidal 256D time embedding followed by a two-layer MLP; noisy residual encoded by a two-layer MLP; child stages jointly encode $(\mathbf Z_{t,\mathrm{diff}}^{(s)},\mathbf Z_{\mathrm{par}}^{(s)},q^{(s)})$ \\
Spatial trunk & Point U-Net with six Point Transformer blocks distributed over three encoder levels, the bottleneck, and two decoder levels; skip connections; internal voxel grids $12^3$ and $6^3$ \\
Spatial attention & 20-neighbor kNN graph, eight attention heads, query chunk 512; one eight-head global-attention block at the bottleneck \\
Interaction fusion & Residual $3D\to D\to D$ adapter and LayerNorm--$256\to64\to1$ score MLP \\
Output & Independent normalized MLP condition projection and scalar prediction head for each active physical coordinate \\
Regularization & SiLU activations; dropout $0$ \\
\bottomrule
\end{tabular}
\end{adjustbox}
\end{table}

The property-specific routing is
\begin{equation}
\text{\begin{adjustbox}{max width=\dimexpr\columnwidth-3em\relax}
$\displaystyle \begin{aligned}
\mathbf B_K^{(s)}
&=
[0.05\mathbf U_{\mathrm{PT}}^{(s)},
 \mathbf E_{\mathrm{vol}}^{(s)},
 0.5\mathbf E_{\mathrm{dev}}^{(s)},
 0.25\mathbf E_{\mathrm{mot}}^{(s)}],\\
\mathbf B_G^{(s)}
&=
[0.05\mathbf U_{\mathrm{PT}}^{(s)},
 0.1\mathbf E_{\mathrm{vol}}^{(s)},
 \mathbf E_{\mathrm{dev}}^{(s)},
 \mathbf E_{\mathrm{mot}}^{(s)}],\\
\mathbf B_{\gamma_y}^{(s)}
&=
[0.05\mathbf U_{\mathrm{PT}}^{(s)},
 0.1\mathbf E_{\mathrm{vol}}^{(s)},
 \mathbf E_{\mathrm{dev}}^{(s)},
 \mathbf E_{\mathrm{mot}}^{(s)}].
\end{aligned}$
\end{adjustbox}}
\label{eq:app-routing}
\end{equation}
Each branch uses an independent normalization, projection, and prediction head. The coefficients balance feature scales and are not probabilities or confidence values.

\subsubsection{Training configuration}
Table~\ref{tab:training-spec} specifies the data split, optimizer, training budget, and checkpoint-selection protocol.

Elastic and Plasticine are trained independently with the same optimization protocol.

\begin{table}[!htbp]
\centering\scriptsize
\caption{Training protocol for each material-family model.}
\label{tab:training-spec}
\vspace{-2ex}
\begin{adjustbox}{max width=\linewidth}
\begin{tabular}{p{0.25\linewidth}p{0.67\linewidth}}
\toprule
Item & Configuration \\
\midrule
Data split & 20 training objects and 4,000 records per family in train dataset: 3,800 training, 100 validation, and 100 reserved records; independent test dataset tree with 8 held-out objects in total (4 per family) and 80 test records in total (40 per family) \\
Update unit & One property-field record per optimizer update; $N_{\mathrm{obs}}$ is sampled uniformly from $\{1,2,4\}$ \\
Optimizer & Fused AdamW~\cite{loshchilov2019adamw} on CUDA; learning rate $10^{-4}$; weight decay $10^{-4}$ \\
Numerics & bfloat16 mixed precision; global gradient-norm clipping at $5.0$ \\
Budget & 50 epochs, i.e., 190,000 optimizer updates per family; one GPU per family-specific model \\
EMA and selection & Decay $0.999$ with a 1,000-update warm-up; select the checkpoint minimizing validation clean-field $x_0$ MSE under EMA weights \\
\bottomrule
\end{tabular}
\end{adjustbox}
\end{table}

The split unit is a property-field realization: its interactions remain together, and test object identities are absent from training. Test GT assets, trajectories, and fields serve only evaluation; inference reconstructs observations from multi-view video.

\subsection{DDIM Sampling}
\label{app:method-34-35}

Each scale starts from an independent Gaussian state and follows the deterministic reverse schedule $0=\tau_0<\cdots<\tau_L=T$, using $L=25$ steps unless otherwise stated. The completed parent is fixed before sampling the next scale. We use velocity prediction~\cite{salimans2022progressive}: for a clean residual $\mathbf Z_0^{(s)}$ and noise $\boldsymbol\epsilon$, the training target is $\mathbf V_{\tau_t}^{(s)}=\sqrt{\bar\alpha_{\tau_t}}\,\boldsymbol\epsilon-\sqrt{1-\bar\alpha_{\tau_t}}\,\mathbf Z_0^{(s)}$. The following two equations are an equivalent factorization of the explicit reverse update in the main text:
\begin{equation}
\text{\begin{adjustbox}{max width=\dimexpr\columnwidth-3em\relax}
$\displaystyle \begin{aligned}
\widehat{\mathbf Z}_{0,\mathrm{diff},t}^{(s)}
&=
\sqrt{\bar\alpha_{\tau_t}}\,
\mathbf Z_{\tau_t,\mathrm{diff}}^{(s)}
-
\sqrt{1-\bar\alpha_{\tau_t}}\,
\widehat{\mathbf V}_{\tau_t}^{(s)},\\
\widehat{\boldsymbol\epsilon}_{\tau_t}^{(s)}
&=
\sqrt{1-\bar\alpha_{\tau_t}}\,
\mathbf Z_{\tau_t,\mathrm{diff}}^{(s)}
+
\sqrt{\bar\alpha_{\tau_t}}\,
\widehat{\mathbf V}_{\tau_t}^{(s)}.
\end{aligned}$
\end{adjustbox}}
\label{eq:app-ddim-v-conversion}
\end{equation}
The deterministic DDIM transition~\cite{song2021ddim} is
\begin{equation}
\text{\begin{adjustbox}{max width=\dimexpr\columnwidth-3em\relax}
$\displaystyle \mathbf Z_{\tau_{t-1},\mathrm{diff}}^{(s)}
=
\sqrt{\bar\alpha_{\tau_{t-1}}}\,
\widehat{\mathbf Z}_{0,\mathrm{diff},t}^{(s)}
+
\sqrt{1-\bar\alpha_{\tau_{t-1}}}\,
\widehat{\boldsymbol\epsilon}_{\tau_t}^{(s)}.$
\end{adjustbox}}
\label{eq:app-ddim-transition}
\end{equation}
Deterministic here means deterministic conditional on the initial Gaussian state; changing that state yields another sample from the learned conditional distribution.

\begin{table}[!htbp]
\centering
\scriptsize
\caption{OBS-only DDIM step ablation on selected examples ($N_{\mathrm{obs}}=4$). Scores use bulk--shear (GK) coordinates and diffusion inference before feasibility projection, without gradient descent. The evaluated instances differ from the complete field-reporting set.}
\label{tab:ablation-ddim}
\vspace{-2ex}
\begin{adjustbox}{max width=\linewidth}
\begin{tabular}{rcccc}
\toprule
\multirow{2}{*}{$L$}
& \multicolumn{2}{c}{Elastic}
& \multicolumn{2}{c}{Plasticine} \\
\cmidrule(lr){2-3}\cmidrule(lr){4-5}
& $R^2\uparrow$ & $r\uparrow$
& $R^2\uparrow$ & $r\uparrow$ \\
\midrule
25   & 0.8640 & 0.9539 & 0.7397 & 0.9125 \\
50   & 0.8544 & 0.9512 & 0.7388 & 0.9117 \\
100  & 0.8502 & 0.9499 & 0.7353 & 0.9101 \\
500  & 0.8456 & 0.9484 & 0.7348 & 0.9097 \\
1000 & 0.8450 & 0.9483 & 0.7346 & 0.9096 \\
\bottomrule
\end{tabular}
\end{adjustbox}
\end{table}

Table~\ref{tab:ablation-ddim} does not show a meaningful benefit from increasing the number of DDIM steps; instead, all metrics decline slightly as sampling becomes longer. Given the additional inference cost, 25 steps provide the most favorable trade-off.

\paragraph{What the sampling ablation measures.}
\label{app:ddim-output-stages}
\textbf{Table~\ref{tab:ablation-ddim} varies DDIM steps $L$, not MPM updates}, and scores raw inference $\mathbf P_{\rm raw}$ before projection or gradient descent. Projection yields $\widehat{\mathbf P}_0=\Pi_{\Omega_\chi}(\mathbf P_{\rm raw})$, and later optimization yields $\widehat{\mathbf P}_R$. For $L=25$, Table~\ref{tab:supp-projection} compares the same outputs: projection barely changes Plasticine and leaves displayed Elastic scores unchanged.

Scores use per-field, per-channel spatial $R^2$ and Pearson $r$ in $(\ln K,\ln G)$ for Elastic and $(\ln K,\ln G,\ln\gamma_y)$ for Plasticine, macro-averaged over channels. \textbf{The fixed DDIM ablation subset differs from the complete field-reporting set}; its scores cannot be subtracted from Table~\ref{tab:field_r2} to measure a paired gradient-descent gain.

\begin{table}[!htbp]
\centering
\small
\caption{Same-output feasibility-projection check for DDIM25. Scores use bulk--shear (GK) $R^2$ and $r$, with the same selected instances and aggregation as Table~\ref{tab:ablation-ddim}. Both columns belong to diffusion inference; neither includes gradient descent.}
\label{tab:supp-projection}
\vspace{-2ex}
\begin{adjustbox}{max width=\linewidth}
\begin{tabular}{lcccc}
\toprule
& \multicolumn{2}{c}{Before projection} & \multicolumn{2}{c}{After projection}\\
\cmidrule(lr){2-3}\cmidrule(lr){4-5}
Material & $R^2$ & $r$ & $R^2$ & $r$\\
\midrule
Elastic & 0.8640 & 0.9539 & 0.8640 & 0.9539\\
Plasticine & 0.7397 & 0.9125 & 0.7403 & 0.9127\\
\bottomrule
\end{tabular}
\end{adjustbox}
\end{table}

\subsection{Differentiable MPM Gradient Descent}
\label{app:mpm-refinement}

The final gradient descent is end-to-end differentiable and uses exactly the quantities summarized by $\mathcal L_{\rm render}$ in the main text: the diffusion field $\widehat{\mathbf P}_0$, cached Gaussian state $\mathcal Q_{\rm can}$, internal-particle support $\mathbf X_{\rm can}$, calibrated cameras, observed RGB images and masks, and interaction configurations. Only the object-particle properties are optimized for $R$ steps; the reconstruction, particle support, cameras, and known scene configuration remain constant.

For interaction $j$, the APIC/MPM solver~\cite{jiang2015apic,jiang2016material} produces particle states $\mathbf S_f^{(j)}(\mathbf P)$ under the candidate field. The differentiable driving operator transports the canonical Gaussians with the simulated particle motion and local deformation,
\begin{equation}
\text{\begin{adjustbox}{max width=\dimexpr\columnwidth-3em\relax}
$\displaystyle \mathcal Q_f^{(j)}(\mathbf P)=\operatorname{DriveGaussians}(\mathcal Q_{\rm can},\mathbf S_f^{(j)}(\mathbf P),\mathbf G^{(j)}).$
\end{adjustbox}}
\label{eq:app-drive-gaussians}
\end{equation}
Gaussian centers and covariance geometry follow the particle state, while reconstructed appearance features and opacities are reused from $\mathcal Q_{\rm can}$. A differentiable Gaussian renderer $\mathcal R$ then produces the RGB image and silhouette,
\begin{equation}
\text{\begin{adjustbox}{max width=\dimexpr\columnwidth-3em\relax}
$\displaystyle (\widehat{\mathcal I}_f^{(j)},\widehat{\mathcal M}_f^{(j)})=\mathcal R(\mathcal Q_f^{(j)}(\mathbf P),\mathcal K^{(j)}).$
\end{adjustbox}}
\label{eq:app-mpm-render}
\end{equation}
The gradient descent objective is
\begin{equation}
\text{\begin{adjustbox}{max width=\dimexpr\columnwidth-3em\relax}
$\displaystyle \begin{aligned}
\mathcal L_{\rm render}(\mathbf P)
={}&\frac1{|\mathcal J|(F-1)}\sum_{j\in\mathcal J}\sum_{f=1}^{F-1}
\bigl[\lambda_{\rm rgb}\,\rho(\widehat{\mathcal I}_f^{(j)}-\mathcal I_f^{(j)})\\
&+\lambda_{\rm mask}\,\operatorname{BCE}(\widehat{\mathcal M}_f^{(j)},\mathcal M_f^{(j)})\bigr],
\end{aligned}$
\end{adjustbox}}
\label{eq:app-render-loss}
\end{equation}
where $\rho$ is the robust photometric penalty and $\lambda_{\rm rgb},\lambda_{\rm mask}$ are fixed weights. The shared frame $f=0$ is excluded because it contains no dynamic material evidence.

Crucially, P2G transfer, constitutive updates, contact, G2P transfer, particle-to-Gaussian driving, and rendering all remain in one computation graph. Consequently, $\nabla_{\mathbf P}\mathcal L_{\rm render}$ is propagated from the rendered image loss through the Gaussian renderer, the driving operator, and the complete MPM rollout to every optimized object-particle parameter. This is the central role of differentiable MPM in our system.

The gradient descent follows exactly the main-text schedule $\mathcal R=\{\eta_r\}_{r=0}^{R-1}$ and updates only the object-particle field, $\widehat{\mathbf P}_{r+1}=\widehat{\mathbf P}_r-\eta_r\nabla_{\widehat{\mathbf P}_r}\mathcal L_r$. Fixed scene properties are read from the known solver configuration when each rollout is assembled and receive no gradient. Non-finite losses or gradients and rollouts leaving the safe MPM stencil reject the current update. After $R$ scheduled steps, $\widehat{\mathbf P}_{\rm deploy}=\widehat{\mathbf P}_R$. For field evaluation only, this field is interpolated to ground-truth object-particle locations.

\FloatBarrier
\section{Additional Experimental Setup}
\label{app:experimental-setup}

\subsection{Benchmark and Interaction Details}
\label{app:datasets}

\paragraph{Physical-Field Generation.}
We consider five physical-field distributions for each object.
A \emph{homogeneous} field assigns a single physical-parameter vector to all object particles.
For \emph{two-region} and \emph{three-region} fields, the canonical object volume is partitioned into two or three spatially coherent regions generated from low-frequency object-relative implicit fields, producing curved interfaces and localized regions rather than fixed planar partitions.
A \emph{core--shell} field assigns different physical parameters to an interior core and the surrounding outer region.
Finally, the \emph{gradient} setting varies the physical parameters continuously along a randomly sampled object-relative direction.
The homogeneous subset is used for cross-method comparison, whereas the four heterogeneous distributions are used for direct field-recovery experiments.

\paragraph{Interaction Generation.}
Each fixed object--field realization is simulated under 12 interactions formed by four canonical orientations
($0^\circ$, $90^\circ$, $180^\circ$, and $270^\circ$)
and three rigid terrains: flat, a $30^\circ$ incline, and a sinusoidal surface.
All interactions of the same realization share the same canonical particle identities and physical-property field.
Each interaction is a free-fall sequence of 20 frames at 60~fps and is rendered from 11 calibrated cameras.
During training, the number of observed interactions is sampled from
$N_{\mathrm{obs}}\in\{1,2,4\}$.

The benchmark contains 20 training object geometries and eight geometrically unseen evaluation objects, with four evaluation objects per constitutive family. For every evaluation object and each of the five distributions, we generate two independent physical-field realizations. The evaluation set therefore contains $8\times5\times2=80$ object--field records: 16 homogeneous records and 64 records across the four heterogeneous distributions.

\begin{figure}[!htbp]
    \centering
    \includegraphics[width=\linewidth]{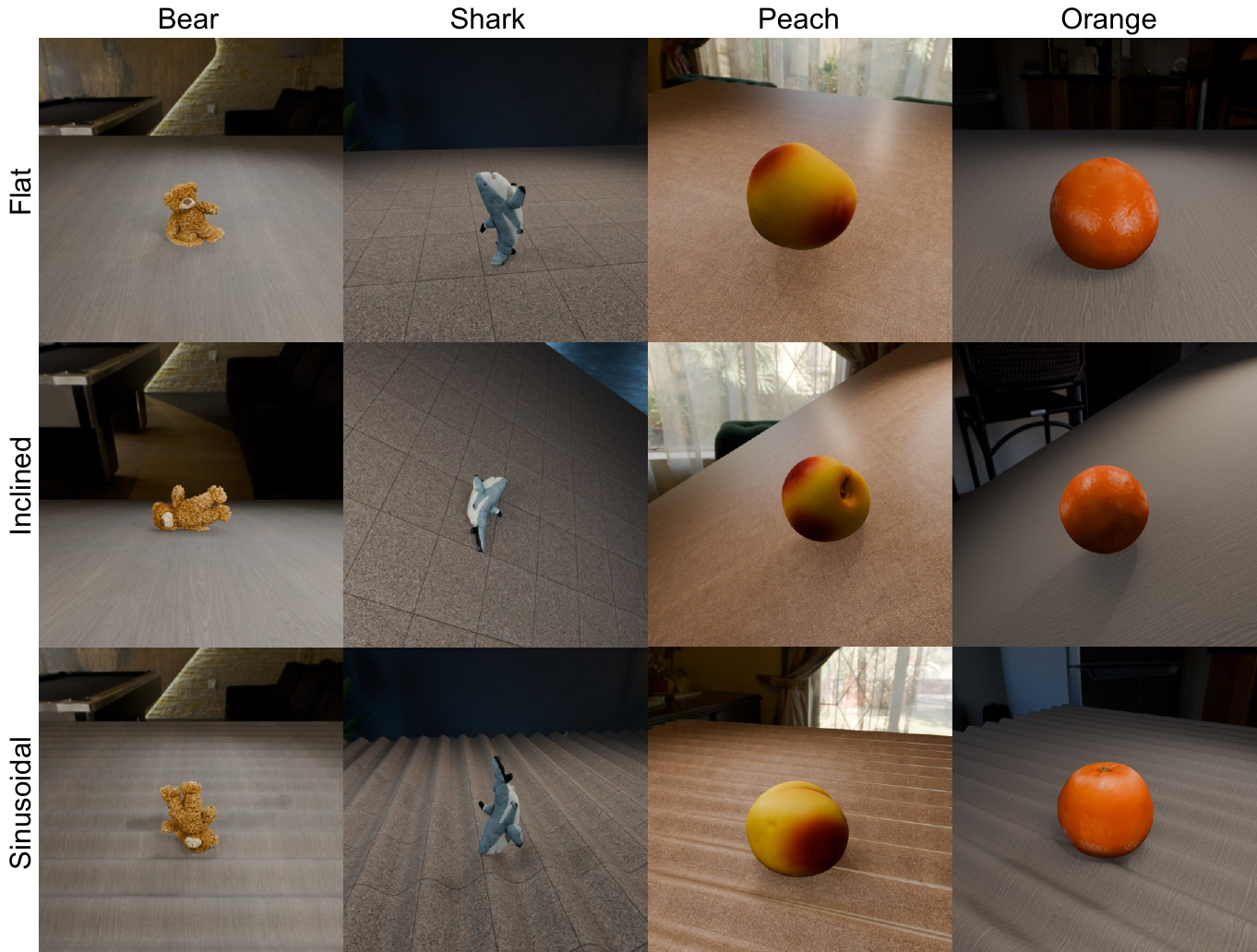}
    \caption{
    \textbf{Additional examples from the HeteroPhys benchmark.}
    Representative geometrically unseen objects and interaction conditions used for evaluation.
    }
    \label{fig:dataset_overview2}
\end{figure}

Figure~\ref{fig:dataset_overview2} shows that evaluation changes both object geometry and the interaction configuration, while the same material field is reused across its pose/terrain variants. The depicted trajectories therefore supply complementary excitations of one object rather than new labels for different materials. Together with Figure~\ref{fig:dataset_overview}, this explains the benchmark's separation of geometry generalization from multi-interaction evidence.

\paragraph{Variation within each heterogeneous-field family.}
\label{app:field-diversity}
\textbf{The four heterogeneous labels specify stochastic generation families rather than four fixed templates.} Region-based fields vary both coherent region layouts and property values; core--shell fields vary the core/shell proportions and values; gradient fields vary direction and profile. These variations satisfy minimum-region-size and property-contrast constraints rather than assigning arbitrary independent values to every particle.

To isolate material-field variation from geometry, we additionally sample 40 GT realizations of each family on one fixed ball geometry, separately for Elastic and Plasticine: $2\times4\times40=320$ fields. This is a supplementary generator diagnostic, not a change to the 80-record evaluation set described above. For every family, all $\binom{40}{2}=780$ pairs are compared on the common particle support. The statistic is spatial RMSE in $\ln E$, normalized by the common generator-wide $\ln E$ range for that material; Table~\ref{tab:supp-diversity} reports the median across pairs. The nonzero differences with geometry held fixed show that knowing the family label does not determine the interior property field.

\begin{table}[!htbp]
\centering
\small
\caption{Within-family variation of GT fields on fixed ball geometry. Each material/family uses 40 realizations and all 780 pairs. Entries are median normalized spatial RMSE in $\ln E$.}
\label{tab:supp-diversity}
\vspace{-2ex}
\begin{adjustbox}{max width=\linewidth}
\begin{tabular}{lcc}
\toprule
Family & Elastic & Plasticine\\
\midrule
Two-region & 0.3868 & 0.4272\\
Three-region & 0.5014 & 0.4156\\
Core--shell & 0.3872 & 0.3888\\
Gradient & 0.2446 & 0.2471\\
\bottomrule
\end{tabular}
\end{adjustbox}
\end{table}

\begin{figure}[!htbp]\centering
\includegraphics[width=0.92\linewidth,height=0.32\textheight,keepaspectratio]{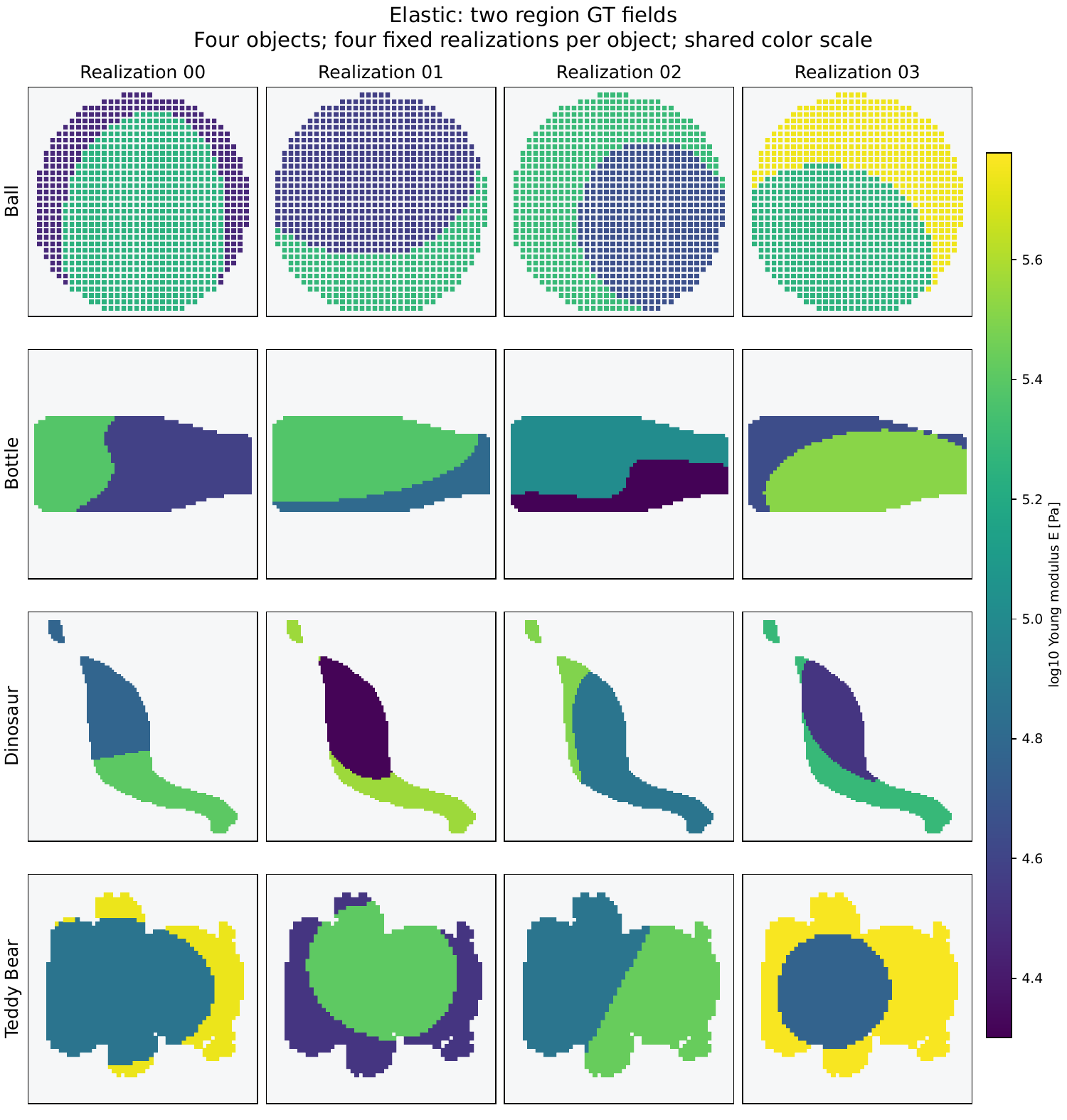}
\caption{Elastic two-region GT fields. Rows hold object geometry and interior slice fixed; columns show realizations 00--03 with a shared material-wide color scale.}
\label{fig:supp-elastic-two}
\end{figure}

\begin{figure}[!htbp]\centering
\includegraphics[width=0.92\linewidth,height=0.32\textheight,keepaspectratio]{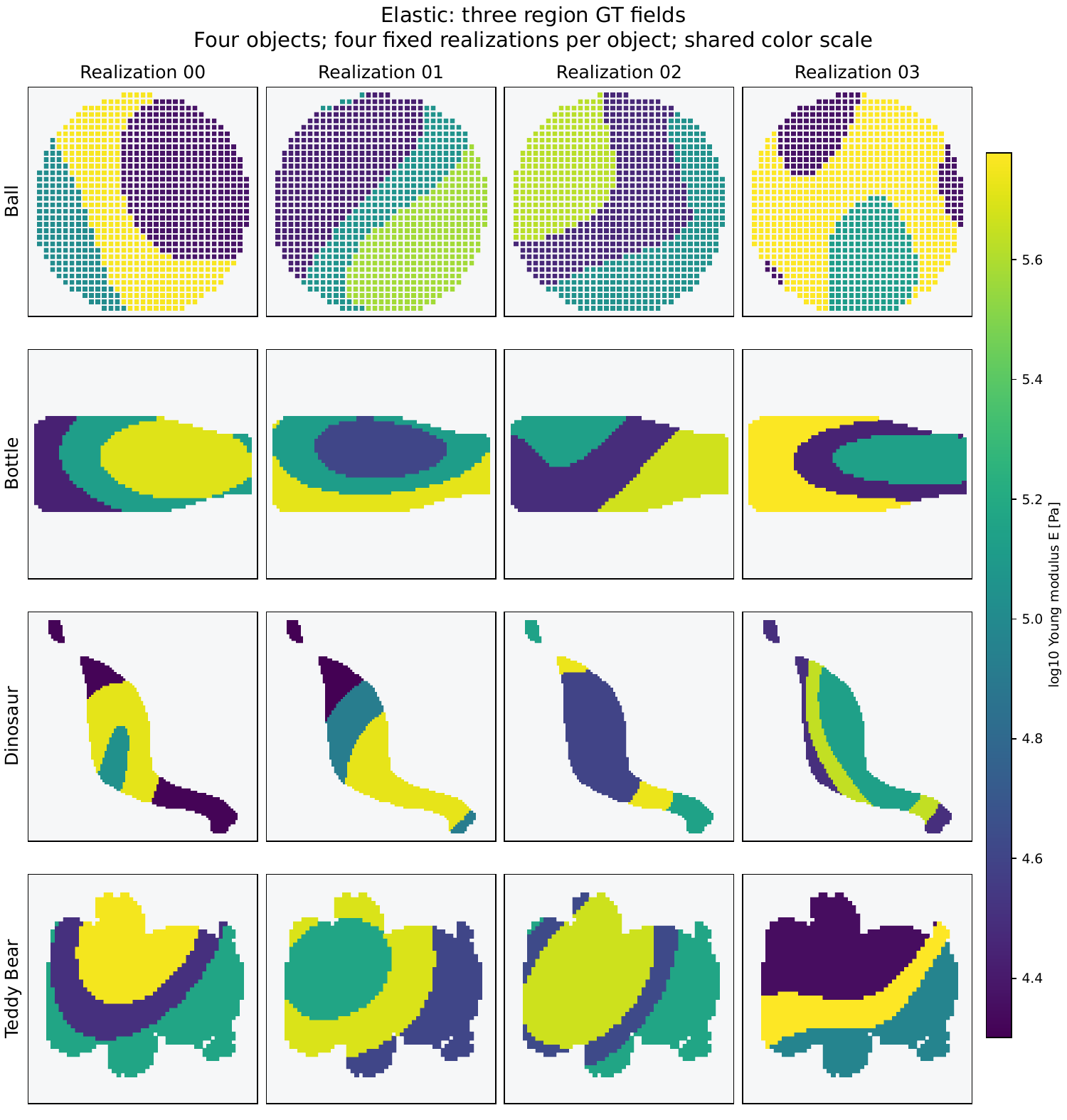}
\caption{Elastic three-region GT fields. Rows hold object geometry and interior slice fixed; columns show realizations 00--03 with a shared material-wide color scale.}
\label{fig:supp-elastic-three}
\end{figure}

\begin{figure}[!htbp]\centering
\includegraphics[width=0.92\linewidth,height=0.32\textheight,keepaspectratio]{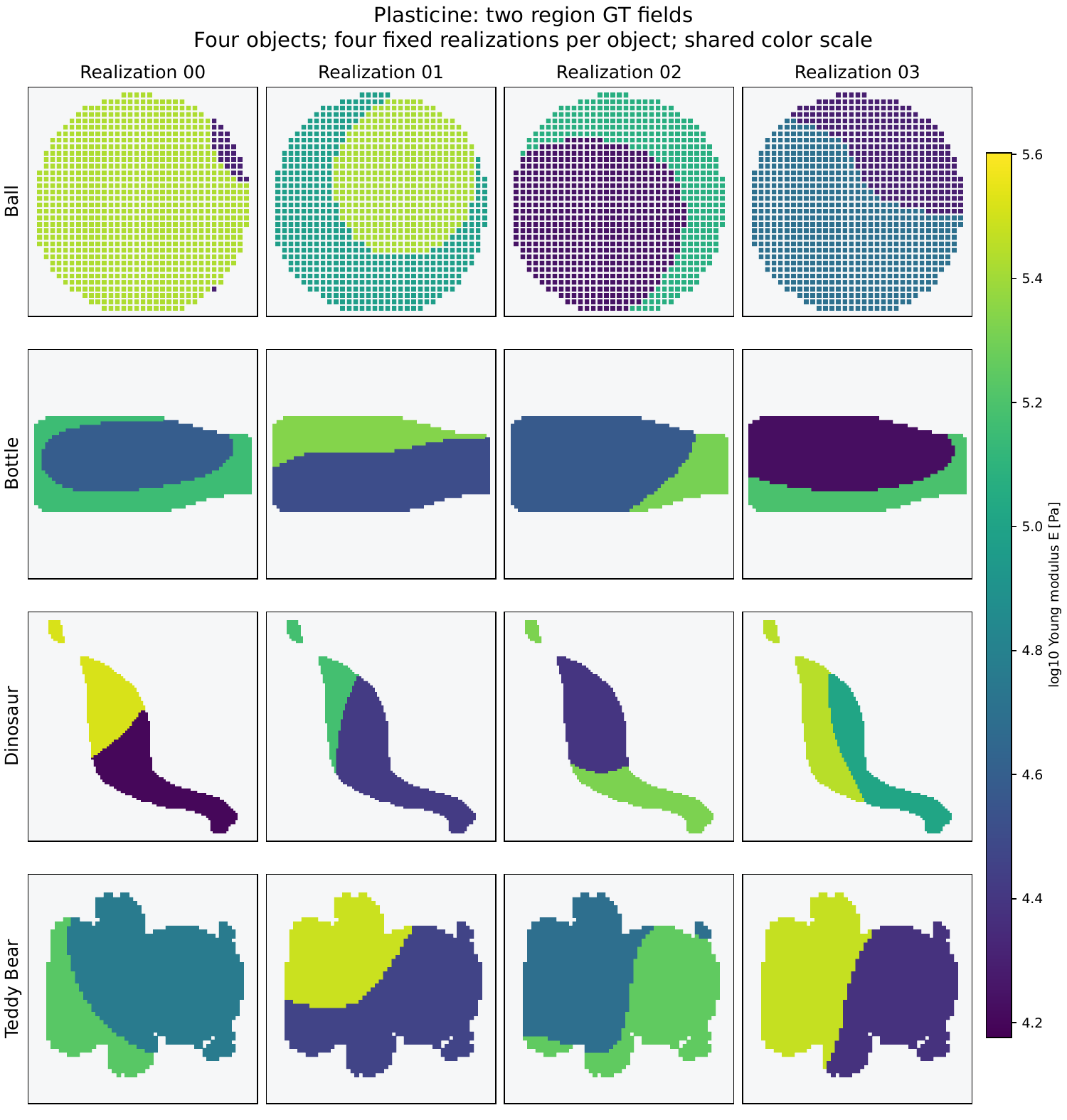}
\caption{Plasticine two-region GT fields. Rows hold object geometry and interior slice fixed; columns show realizations 00--03 with a shared material-wide color scale.}
\label{fig:supp-plastic-two}
\end{figure}

\begin{figure}[!htbp]\centering
\includegraphics[width=0.92\linewidth,height=0.32\textheight,keepaspectratio]{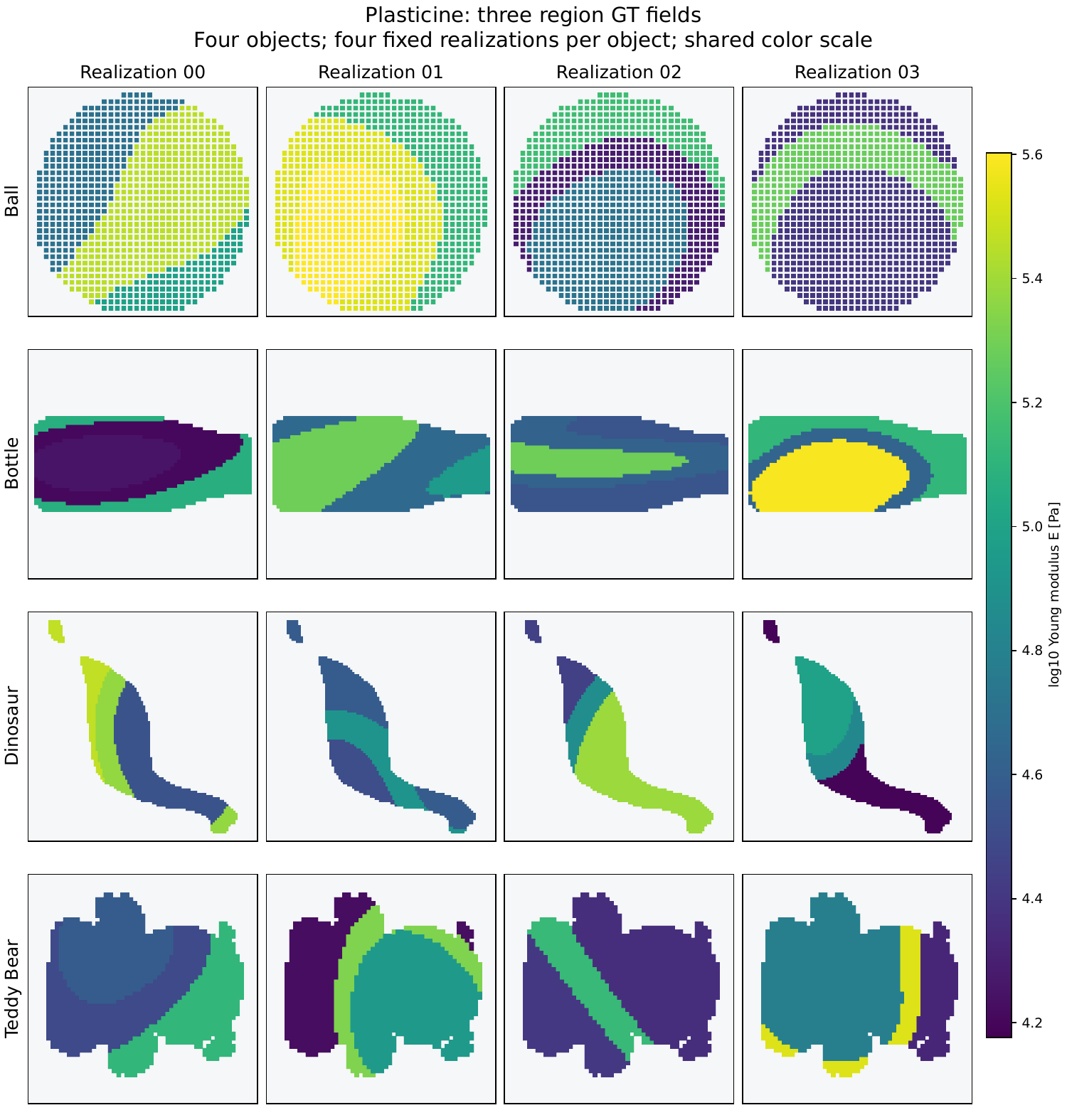}
\caption{Plasticine three-region GT fields. Rows hold object geometry and interior slice fixed; columns show realizations 00--03 with a shared material-wide color scale.}
\label{fig:supp-plastic-three}
\end{figure}

Figures~\ref{fig:supp-elastic-two}--\ref{fig:supp-plastic-three} complement this statistic with interior slices of four objects. Each object/family uses the fixed realization indices 00--03, independent of prediction quality. Geometry and slice are fixed within each row; all panels for one material share a color scale. The images display $\log_{10}(E/\mathrm{Pa})$ for readability, whereas the statistic uses $\ln E$; range-normalized RMSE is invariant to this common log-base conversion. These experiments characterize variation within the specified generation families; they do not add new geometry, interaction, or constitutive families.
Table~\ref{tab:supp-diversity} shows lower but nonzero Gradient medians than the discrete-region families. Figures~\ref{fig:supp-elastic-two}--\ref{fig:supp-plastic-three} show Elastic and Plasticine examples: both region boundaries and stiffness vary across realizations at fixed geometry.

\subsection{Unified Evaluation Protocol}
\label{app:evaluation-protocol}

\paragraph{Heterogeneous-Field Recovery.}
For physical channel $c$, let $z_c$ denote the coordinate evaluated at the canonical object-particle query locations; fixed scene rows are excluded.
We compute
\begin{equation}
\text{\begin{adjustbox}{max width=\dimexpr\columnwidth-3em\relax}
$\displaystyle R_c^2
=
1-
\frac{
\sum_{j=1}^{M}
\left(
\widehat z_c(\mathbf q_j)-z_c^{*}(\mathbf q_j)
\right)^2
}{
\sum_{j=1}^{M}
\left(
z_c^{*}(\mathbf q_j)-\overline{z_c^{*}}
\right)^2
},$
\end{adjustbox}}
\label{eq:app-field-r2}
\end{equation}
where the mean in the denominator is taken over the canonical query locations of the corresponding field realization.

We evaluate Elastic fields in $(\log K,\log G)$ and Plasticine fields in $(\log K,\log G,\log\gamma_y)$.
$R_c^2$ is computed independently for each field realization and parameter channel, and then averaged over realizations of the same object and field distribution.
The object-level headline score macro-averages the active physical channels:
\begin{equation}
\text{\begin{adjustbox}{max width=\dimexpr\columnwidth-3em\relax}
$\displaystyle R^2_{\mathrm{Elastic}}
=
\frac{1}{2}
\left(
R^2_{\log K}+R^2_{\log G}
\right),
\qquad
R^2_{\mathrm{Plasticine}}
=
\frac{1}{3}
\left(
R^2_{\log K}+R^2_{\log G}+R^2_{\log\gamma_y}
\right).$
\end{adjustbox}}
\label{eq:app-field-r2-macro}
\end{equation}
A score of $R^2=0$ corresponds to predicting the spatial mean of the corresponding ground-truth channel, while negative values perform worse than this constant-field baseline.

Unless explicitly marked as a diffusion-only diagnostic, headline field-recovery and rollout metrics use the final field after gradient descent $\widehat{\mathbf P}_{\mathrm{deploy}}$. We additionally retain the raw decode $\mathbf P_{\mathrm{raw}}$, the diffusion-inference output including feasibility projection $\widehat{\mathbf P}_0=\Pi_{\Omega_\chi}(\mathbf P_{\mathrm{raw}})$, and the fraction of clipped entries as diagnostics of diffusion extrapolation and feasibility projection. Field-recovery metrics spatially interpolate $\widehat{\mathbf P}_{\mathrm{deploy}}$ from the reconstruction-injected support to simulator-native GT object-particle query locations; scene particles are never scored.

GT and OBS denote two information regimes. GT histories use clean simulator trajectories; OBS histories pass through rendering, reconstruction, tracking, temporal differencing, and local deformation estimation. GT therefore acts as an upper-bound diagnostic, whereas OBS measures end-to-end deployment performance. Test-time inference uses OBS only.

\paragraph{Quantitative evaluation of the Figure~\ref{fig:interaction_ambiguity} example.} Table~\ref{tab:interaction_condition_rendering} reports dynamic-frame rendering on conditioning scenes, with six samples per condition. Increasing OBS interactions from one to four improves PSNR by $1.93$ dB and SSIM by $0.01774$, approaching GT conditioning.

\begin{table}[!htbp]
\centering
\caption{\textbf{Dynamic rendering quality for the Figure~\ref{fig:interaction_ambiguity} example.} PSNR and SSIM are evaluated on the conditioning scenes; higher is better. Each condition contains six samples; values are mean $\pm$ standard deviation.}
\label{tab:interaction_condition_rendering}
\vspace{-2ex}
\small
\begin{adjustbox}{max width=\linewidth}\begin{tabular}{lccc}
\toprule
Condition & Samples & PSNR $\uparrow$ & SSIM $\uparrow$ \\
\midrule
GT input & 6 & $31.46466\pm0.03955$ & $0.98884\pm0.00036$ \\
OBS, $N_{\rm obs}=1$ & 6 & $29.28322\pm0.07330$ & $0.96954\pm0.00074$ \\
OBS, $N_{\rm obs}=2$ & 6 & $30.26425\pm0.06940$ & $0.97824\pm0.00050$ \\
OBS, $N_{\rm obs}=4$ & 6 & $31.21455\pm0.04459$ & $0.98728\pm0.00050$ \\
\bottomrule
\end{tabular}
\end{adjustbox}
\end{table}

\subsection{Cross-Method Evaluation Protocol on Homogeneous Fields}
\label{app:baseline_protocol}

Table~\ref{tab:cross_method_prediction} uses the homogeneous subset for a compatible, observation-matched comparison. \textbf{The compared baselines use spatially uniform parameters and cannot exactly represent a heterogeneous field.} Other heterogeneous methods, including M-PhyGs~\cite{wada2026mphygs}, use different material representations and estimation protocols.

All methods use the same held-out \emph{New Pose + New Terrain} target sequences and the same CD/PSNR/SSIM implementation. The target initial orientation and terrain are absent from the identification observations. Estimated parameters are frozen before target simulation, and target frames are never used for fitting, gradient descent, interaction selection, or early stopping.

For the observation-matched comparison, all baselines use one fixed identification interaction per realization.
We report \method{} under the same $N_{\mathrm{obs}}=1$ budget and additionally with $N_{\mathrm{obs}}=4$ interactions to quantify the benefit of multi-interaction evidence.
PAC-NeRF~\cite{li2023pacnerf}, GIC~\cite{cai2024gic}, and MASIV~\cite{zhao2025masiv} are evaluated on Elastic and Plasticine subsets; Spring-Gaus~\cite{zhong2024springgaus} is evaluated only on Elastic because its spring-mass formulation does not support the Plasticine constitutive family.

For geometric metrics, predicted and GT states are converted to point sets using the same sampling procedure. CD is symmetric and PSNR and SSIM are computed per rendered frame and camera view and then averaged. No post-hoc rigid alignment to the target state is applied.

\paragraph{Heterogeneous fields versus homogeneous mean approximations.} To quantify the effect of spatial variation on heterogeneous objects, we compare each recovered field with a homogeneous approximation formed by taking the arithmetic mean of its particle-wise physical parameters ($E$, $\nu$, and $\tau_y$ for Plasticine) and assigning those means to every particle. The approximation is not fitted or retrained. For each field, both rollouts use the same Gaussian appearance, three target scenes, 11 cameras, and 20 frames, and are compared against the same masked target images on a black background. We exclude the common initial frame and average metrics over scenes and then equally over fields.

\begin{table}[!htbp]
\centering
\caption{\textbf{Heterogeneous fields versus homogeneous mean approximations.} Dynamic-frame PSNR and SSIM are averaged over fields; higher is better.}
\label{tab:heterogeneous_mean_comparison}
\vspace{-2ex}
\small
\begin{adjustbox}{max width=\linewidth}\begin{tabular}{lrrrrr}
\toprule
Material & Fields & \multicolumn{2}{c}{PSNR $\uparrow$} & \multicolumn{2}{c}{SSIM $\uparrow$} \\
\cmidrule(lr){3-4}\cmidrule(lr){5-6}
 & & Mean & Hetero. & Mean & Hetero. \\
\midrule
Elastic & 16 & 27.9252 & \textbf{33.1951} & 0.9720 & \textbf{0.9863} \\
Plasticine & 16 & 27.7016 & \textbf{29.8207} & 0.9784 & \textbf{0.9836} \\

\bottomrule
\end{tabular}
\end{adjustbox}
\end{table}

Table~\ref{tab:heterogeneous_mean_comparison} shows that retaining spatial variation improves mean PSNR by 5.27/2.12 dB for Elastic/Plasticine and improves SSIM. This compares each field with its spatial mean, not an optimized homogeneous fit; individual scenes need not all improve.

\FloatBarrier
\section{Additional Experimental Results}
\label{app:experimental-results}

\subsection{Parameter-Wise Heterogeneous Field Recovery}
\label{app:field_parameter_results}

Table~\ref{tab:field_r2} reports the main object-wise field-recovery score after macro-averaging active physical coordinates. Here we expose the complementary parameter-wise results. Metrics are computed independently for each field realization over canonical query locations, averaged over realizations of the same object and distribution, and finally averaged over held-out objects.

For the bulk--shear parameterization, we report $(\log K,\log G)$ for Elastic and $(\log K,\log G,\log\gamma_y)$ for Plasticine.
Tables~\ref{tab:elastic_parameter_r2} and~\ref{tab:plasticine_parameter_r2} report bulk--shear and converted $(\log E,\nu)$ or $(\log E,\nu,\log\tau_y)$ scores. Plasticine $\nu$ and $\tau_y$ have lower $R^2$; Table~\ref{tab:decoded_parameter_mae} complements these with absolute errors.

\begin{table}[!htbp]
\centering
\caption{\textbf{Parameter-wise $R^2$ for Elastic heterogeneous fields.}}
\label{tab:elastic_parameter_r2}
\vspace{-2ex}
\small
\begin{adjustbox}{max width=\linewidth}
\begin{tabular}{llccccc}
\toprule
Coordinate & Parameter
& Two-region & Three-region & Core--shell & Gradient & Mean \\
\midrule
\multirow{2}{*}{Bulk--shear}
& $\log K$
& 0.8198 & 0.8070 & 0.7659 & 0.8422 & 0.8087 \\
& $\log G$
& 0.8176 & 0.8092 & 0.8433 & 0.8480 & 0.8295 \\
\midrule
\multirow{2}{*}{Decoded}
& $\log E$
& 0.8209 & 0.8100 & 0.8431 & 0.8549 & 0.8322 \\
& $\nu$
& 0.6170 & 0.3231 & 0.7170 & 0.3348 & 0.4979 \\
\bottomrule
\end{tabular}
\end{adjustbox}
\end{table}

\begin{table}[!htbp]
\centering
\caption{\textbf{Parameter-wise $R^2$ for Plasticine heterogeneous fields.}}
\label{tab:plasticine_parameter_r2}
\vspace{-2ex}
\small
\begin{adjustbox}{max width=\linewidth}
\begin{tabular}{llccccc}
\toprule
Coordinate & Parameter
& Two-region & Three-region & Core--shell & Gradient & Mean \\
\midrule
\multirow{3}{*}{Bulk--shear}
& $\log K$
& 0.8412 & 0.4935 & 0.6909 & 0.6914 & 0.6792 \\
& $\log G$
& 0.8540 & 0.3529 & 0.7016 & 0.6432 & 0.6379 \\
& $\log \gamma_y$
& 0.3422 & 0.8318 & 0.6724 & 0.4681 & 0.5786 \\
\midrule
\multirow{3}{*}{Decoded}
& $\log E$
& 0.8674 & 0.3923 & 0.7128 & 0.6737 & 0.6615 \\
& $\nu$
& -0.3546 & -0.8562 & -0.7164 & -1.8223 & -0.9374 \\
& $\log \tau_y$
& 0.2590 & 0.0850 & 0.0748 & -1.8537 & -0.3587 \\
\bottomrule
\end{tabular}
\end{adjustbox}
\end{table}

\paragraph{Error After Physical Decoding.}
Because $R^2$ depends on the spatial variance of the ground-truth field, we additionally evaluate the physically decoded parameters using
$\mathrm{MAE}(\log E)$,
$\mathrm{MAE}(\nu)$,
and, for Plasticine,
$\mathrm{MAE}(\log\tau_y)$:

\begin{equation}
\text{\begin{adjustbox}{max width=\dimexpr\columnwidth-3em\relax}
$\displaystyle \mathrm{MAE}_c
=
\frac{1}{M}
\sum_{j=1}^{M}
\left|
\widehat z_c(\mathbf q_j)-z_c^*(\mathbf q_j)
\right|,$
\end{adjustbox}}
\label{eq:app-parameter-mae}
\end{equation}
with $z_c=\log E$, $z_c=\nu$, or $z_c=\log\tau_y$ as appropriate.

\begin{table}[!htbp]
\centering
\caption{\textbf{MAE after physical decoding.}}
\label{tab:decoded_parameter_mae}
\vspace{-2ex}
\small
\begin{adjustbox}{max width=\linewidth}
\begin{tabular}{llccccc}
\toprule
Material & Metric
& Two-region & Three-region & Core--shell & Gradient & Mean \\
\midrule
\multirow{2}{*}{Elastic}
& $\mathrm{MAE}(\log E)$
& 0.2125 & 0.2639 & 0.1600 & 0.1230 & 0.1898 \\
& $\mathrm{MAE}(\nu)$
& 0.0224 & 0.0260 & 0.0209 & 0.0170 & 0.0216 \\
\midrule
\multirow{3}{*}{Plasticine}
& $\mathrm{MAE}(\log E)$
& 0.2765 & 0.4551 & 0.4126 & 0.1902 & 0.3336 \\
& $\mathrm{MAE}(\nu)$
& 0.0525 & 0.0573 & 0.0600 & 0.0339 & 0.0509 \\
& $\mathrm{MAE}(\log \tau_y)$
& 0.4592 & 0.6614 & 0.4907 & 0.4076 & 0.5047 \\
\bottomrule
\end{tabular}
\end{adjustbox}
\end{table}

Tables~\ref{tab:elastic_parameter_r2}--\ref{tab:decoded_parameter_mae} show that Elastic mean $R^2$ remains $0.8087/0.8295$ for $\ln K/\ln G$ and $0.8322$ for $\ln E$. Plasticine retains $R^2=0.6615$ for $\ln E$ but has lower scores for $\nu$ and $\ln\tau_y$; MAE complements these variance-normalized scores.

\paragraph{Why directly calculated parameters can have different $R^2$.}
\label{app:decoded-error-analysis}
The following analysis uses the same predicted fields as Tables~\ref{tab:plasticine_parameter_r2} and~\ref{tab:decoded_parameter_mae}; the coordinate conversion in Section~\ref{app:coordinate-equivalence} does not change them. Here $\log=\ln$.

\emph{Poisson's ratio depends on a ratio of recovered moduli.}
Let $e_K=\ln\widehat K-\ln K$, $e_G=\ln\widehat G-\ln G$, and $r=K/G$. Then the log-ratio error is $e_K-e_G$, and to first order,
\begin{equation}
\widehat\nu-\nu\simeq\frac{9r}{2(3r+1)^2}(e_K-e_G).
\label{eq:supp-nu-error}
\end{equation}
Thus individual $K$ and $G$ errors are not sufficient to determine the $\nu$ error: their alignment matters. On the Plasticine reporting fields, the mean squared log-ratio error decomposes as $0.210423+0.218085-0.308203\simeq0.120306$. The first-order expression has mean correlation $0.9931$ with the actual $\nu$ error, with mean residual-energy fraction $2.96\%$. It is an explanatory approximation, not a replacement for exact decoding.

\emph{Yield stress combines shear and yield-strain errors.}
Since $\tau_y=2G\gamma_y$, defining $e_\gamma=\ln\widehat\gamma_y-\ln\gamma_y$ gives the exact identities
\begin{equation}
e_\tau=e_G+e_\gamma,\qquad
\operatorname{MSE}_{\ln\tau}=\mathbb E[e_G^2]+\mathbb E[e_\gamma^2]+2\mathbb E[e_Ge_\gamma].
\label{eq:supp-tau-error}
\end{equation}
The measured terms average to $0.218085+0.189650+0.016077\simeq0.423813$. Unlike the difference controlling $\nu$, same-direction errors add for $\ln\tau_y$. This explains why separate bulk--shear-channel scores need not translate into the same decoded-channel scores.

\emph{A high decoded $R^2$ imposes a target-dependent precision requirement.}
For each field and channel, $R^2=1-\operatorname{MSE}/\operatorname{Var}(y)$, so $R^2\geq q$ requires exactly
\begin{equation}
\operatorname{RMSE}(\widehat y-y)\leq\sigma_y\sqrt{1-q}.
\label{eq:supp-precision-budget}
\end{equation}
\textbf{When the spatial target variation is small, even a modest absolute error occupies a large fraction of this budget.} For example, using the mean Plasticine $\nu$ standard deviation $0.0533$ as an indicative scale, $R^2=0.9$ requires decoded RMSE about $0.0169$; the corresponding scale for Gradient $\nu$ is $0.0091$. These illustrate the precision demanded by the score, not universal tolerances for every field.

Table~\ref{tab:supp-tau-variance} compares the same fields before and after conversion: mean $R^2$ for $\ln K$, $\ln G$, and $\ln\gamma_y$ is $0.6792$, $0.6379$, and $0.5786$ (Table~\ref{tab:plasticine_parameter_r2}); $\tau_y=2G\gamma_y$ is derived from them. Gradient $\ln\tau_y$ has the smallest MAE but $5.2$--$8.7$ times less GT variance than the other families. The identity $\operatorname{Var}(\ln\tau)=\operatorname{Var}(\ln G)+\operatorname{Var}(\ln\gamma)+2\operatorname{Cov}(\ln G,\ln\gamma)$ gives $0.178858+0.450257-0.534906\simeq0.094210$ for Gradient. GT variation can cancel without prediction errors cancelling, so smaller MAE can coexist with lower $R^2$.

\begin{table}[!htbp]
\centering
\small
\setlength{\tabcolsep}{4pt}
\caption{Plasticine field metrics before and after conversion to conventional parameters, on the same fields as Tables~\ref{tab:plasticine_parameter_r2}--\ref{tab:decoded_parameter_mae}. Pre-decoding columns use our principal log bulk--shear coordinates; decoded columns report the derived $\ln\tau_y$. Each quantity is computed per output before averaging.}
\label{tab:supp-tau-variance}
\vspace{-2ex}
\begin{adjustbox}{max width=\linewidth}
\begin{tabular}{lrrrrrr}
\toprule
& \multicolumn{3}{c}{Before decoding: $R^2$} & \multicolumn{3}{c}{Decoded $\ln\tau_y$}\\
\cmidrule(lr){2-4}\cmidrule(lr){5-7}
Family & $\ln K$ & $\ln G$ & $\ln\gamma_y$ & $R^2$ & MAE & GT variance\\
\midrule
Two-region & 0.8412 & 0.8540 & 0.3422 & 0.2590 & 0.4592 & 0.4942\\
Three-region & 0.4935 & 0.3529 & 0.8318 & 0.0850 & 0.6614 & 0.8221\\
Core--shell & 0.6909 & 0.7016 & 0.6724 & 0.0748 & 0.4907 & 0.7605\\
Gradient & 0.6914 & 0.6432 & 0.4681 & -1.8537 & 0.4076 & 0.0942\\
\bottomrule
\end{tabular}
\end{adjustbox}
\end{table}

The exact aggregate relation is $\operatorname{mean}(\operatorname{MSE}/\operatorname{Var})=1-\operatorname{mean}(R^2)$; dividing mean RMSE by mean GT standard deviation does not recover it. Changing units or log base does not change $R^2$. \textbf{We therefore interpret constitutive-coordinate scores, decoded absolute errors, and physical rollouts together.}

\paragraph{Dynamic effects of controlled parameter changes.}
For Plasticine, we retain GT $E$ and vary $\nu$ and $\tau_y$ individually or together, leaving other parameters at GT. These fields are constructed to match target $R^2$ and MAE values derived from the reported conventional- and bulk--shear-coordinate recovery results. We report mean $(K,G,\gamma_y)$ macro $R^2$ and dynamic PSNR across Plasticine objects under the standard evaluation protocol.

\begin{table}[!htbp]
\centering
\caption{Controlled changes to Plasticine parameters and their effect on bulk--shear field accuracy and dynamic rendering. Higher is better for both metrics.}
\label{tab:controlled-parameter-dynamics}
\vspace{-2ex}
\small
\begin{adjustbox}{max width=\linewidth}
\begin{tabular}{lrr}
\toprule
Parameter setting & $KG\gamma_y$ macro $R^2\uparrow$ & Dynamic PSNR $\uparrow$ \\
\midrule
Ground truth & 1.0000 & 31.837 \\
Change $\nu$ only & 0.9880 & 31.303 \\
Change $\tau_y$ only & 0.9859 & 31.290 \\
Change $\nu$ and $\tau_y$ & 0.9840 & 30.923 \\
\bottomrule
\end{tabular}
\end{adjustbox}
\end{table}

Table~\ref{tab:controlled-parameter-dynamics} shows PSNR reductions of $0.534/0.547$ dB when varying $\nu/\tau_y$ individually, and $0.914$ dB when varying both, with bulk--shear $R^2=0.9840$. These controlled perturbations can coexist with accurate bulk--shear fields and similar dynamics; they do not establish accuracy for every recovered field.

\subsection{Diffusion Inference and Gradient Descent}
\label{app:initialization-comparison}
Diffusion inference and gradient descent form the two phases of the pipeline. Table~\ref{tab:supp-initialization-reference} isolates their contributions; Section~\ref{app:diffusion-vs-regression} separately compares diffusion with deterministic regression.

\paragraph{Matched evaluation protocol.}
\textbf{All four configurations use the same held-out heterogeneous fields, observed interactions, parameterizations, query supports, and active log bulk--shear $R^2$ metrics.} The gradient-descent configurations use the same observed-image objective (Section~\ref{app:mpm-refinement}).

We compare four configurations:
(i) diffusion inference without gradient descent;
(ii) direct gradient descent from a fixed feasible initialization under a diffusion-inference-time budget;
(iii) the same diffusion predictions followed by 30 gradient-descent updates; and
(iv) the budgeted direct-GD fields followed by the same 30 additional updates.
Both refinement configurations use identical settings and update budgets.

\begin{table}[!htbp]
\centering
\small
\caption{Record-matched comparison of diffusion inference and direct spatial-field optimization on heterogeneous materials. Scores are active-channel log bulk--shear $R^2$, evaluated on identical field realizations and query supports.}
\label{tab:supp-initialization-reference}
\vspace{-2ex}
\begin{adjustbox}{max width=\linewidth}
\begin{tabular}{lrr}
\toprule
Configuration & Elastic & Plasticine\\
\midrule
(i) Diffusion inference
    & 0.6377 & 0.4618\\
(ii) Direct GD (time budget)
    & -0.4352 & -1.0199\\
(iii) Diffusion inference + 30 GD updates
    & 0.8191 & 0.6319\\
(iv) Budgeted direct GD + 30 updates
    & 0.2578 & -0.6343\\
\bottomrule
\end{tabular}
\end{adjustbox}
\end{table}

\paragraph{Paired results.}
Diffusion inference achieves $R^2=0.6377/0.4618$ for Elastic/Plasticine, versus $-0.4352/-1.0199$ for budgeted direct gradient descent (Table~\ref{tab:supp-initialization-reference}).

Thirty MPM updates improve the same diffusion predictions to $0.8191/0.6319$ ($+0.1814/+0.1701$); the same additional updates yield $0.2578/-0.6343$ for direct gradient descent. \textbf{Diffusion provides the stronger initialization, while physics-based gradient descent further improves recovery.}

\paragraph{Online time budget.}
The mean diffusion-inference times are $64.85$ s for Elastic and $67.55$ s for Plasticine. Direct gradient descent is assigned the corresponding inference-time budget, but complete optimization updates may exceed this limit. The resulting actual mean runtimes are $83.97$ s and $105.46$ s, respectively, with 1--3 completed updates.

The additional 30 gradient-descent updates require $1234.76$ s and $2387.65$ s on average. Even with this larger optimization budget, direct gradient descent achieves lower field-recovery accuracy than diffusion inference alone under the evaluated protocol.

This online-cost comparison excludes offline diffusion training and does not establish a universal speedup factor.

\subsection{Conditional Diffusion versus Deterministic Field Regression}
\label{app:diffusion-vs-regression}
Table~\ref{tab:diffusion-regression} replaces diffusion with deterministic field regression while retaining physical history features, interaction fusion, evidence routing, and the $6\to18\to$particle hierarchy. Both models use width 256, six spatial blocks, and eight attention heads per stage. Regression removes noise, timestep conditioning, and denoising, directly predicting the encoded GT field with MSE loss. Both use the same training schedule mixing GT, perturbed GT, and stop-gradient predicted parents; inference uses predicted parents.

Both predictors are evaluated before gradient descent on the same held-out OBS inputs ($N_{\rm obs}=4$), queries, material transforms, feasibility treatment, and metric aggregation (Section~\ref{app:evaluation-protocol}). Diffusion uses 25 DDIM steps per scale and one predeclared seed per record without GT-based selection. Active log bulk--shear scores use $(\ln K,\ln G)$ for Elastic and $(\ln K,\ln G,\ln\gamma_y)$ for Plasticine.

\begin{table}[!htbp]
\centering\small
\caption{Stochastic diffusion versus deterministic regression at inference, without subsequent gradient descent. Both models use width 256. Scores are active-channel bulk--shear $R^2$ on held-out objects; neither predictor receives gradient descent.}
\label{tab:diffusion-regression}
\vspace{-2ex}
\begin{adjustbox}{max width=\linewidth}
\begin{tabular}{lrr}
\toprule
Predictor & Elastic $R^2\uparrow$ & Plasticine $R^2\uparrow$\\
\midrule
Diffusion (stochastic) & 0.6377 & 0.4618\\
Regression (deterministic) & -2.671515 & -13.705970\\
\bottomrule
\end{tabular}
\end{adjustbox}
\end{table}

\textbf{The deterministic regressor yields test $R^2=-2.671515/-13.705970$ for Elastic/Plasticine, versus $0.6377/0.4618$ for diffusion.} Its GK MAE is $1.013493/1.072824$ across 16 test records per material; raw and projected scores are identical. Training fit is a qualitative observation rather than a reported training-set metric.

\subsection{An Example of Similar Observed Fits and Different Unseen Predictions}
\label{app:matched-motion-example}
\begin{table}[!htbp]\centering
\small
\caption{Property and motion metrics for the illustrated Orange three-region example. The field is frozen before the unseen sine/$270^\circ$ rollout.}
\label{tab:supp-orange-example}
\vspace{-2ex}
\begin{adjustbox}{max width=\linewidth}
\begin{tabular}{lrr}
\toprule
Metric & Field A (2026) & Field B (7777)\\
\midrule
Bulk--shear macro $R^2$ & -0.6267 & -0.9933\\
Mean $\ln K/\ln G$ MAE & 0.9639 & 1.0867\\
Observed xyz RMSE (mm) & 13.4697 & 13.3845\\
Unseen xyz RMSE (mm) & 10.1270 & 15.7942\\
Unseen final-frame mean particle error (mm) & 25.1565 & 45.9080\\
\bottomrule
\end{tabular}
\end{adjustbox}
\end{table}
\begin{figure}[!htbp]\centering
\includegraphics[width=0.82\linewidth,height=0.36\textheight,keepaspectratio]{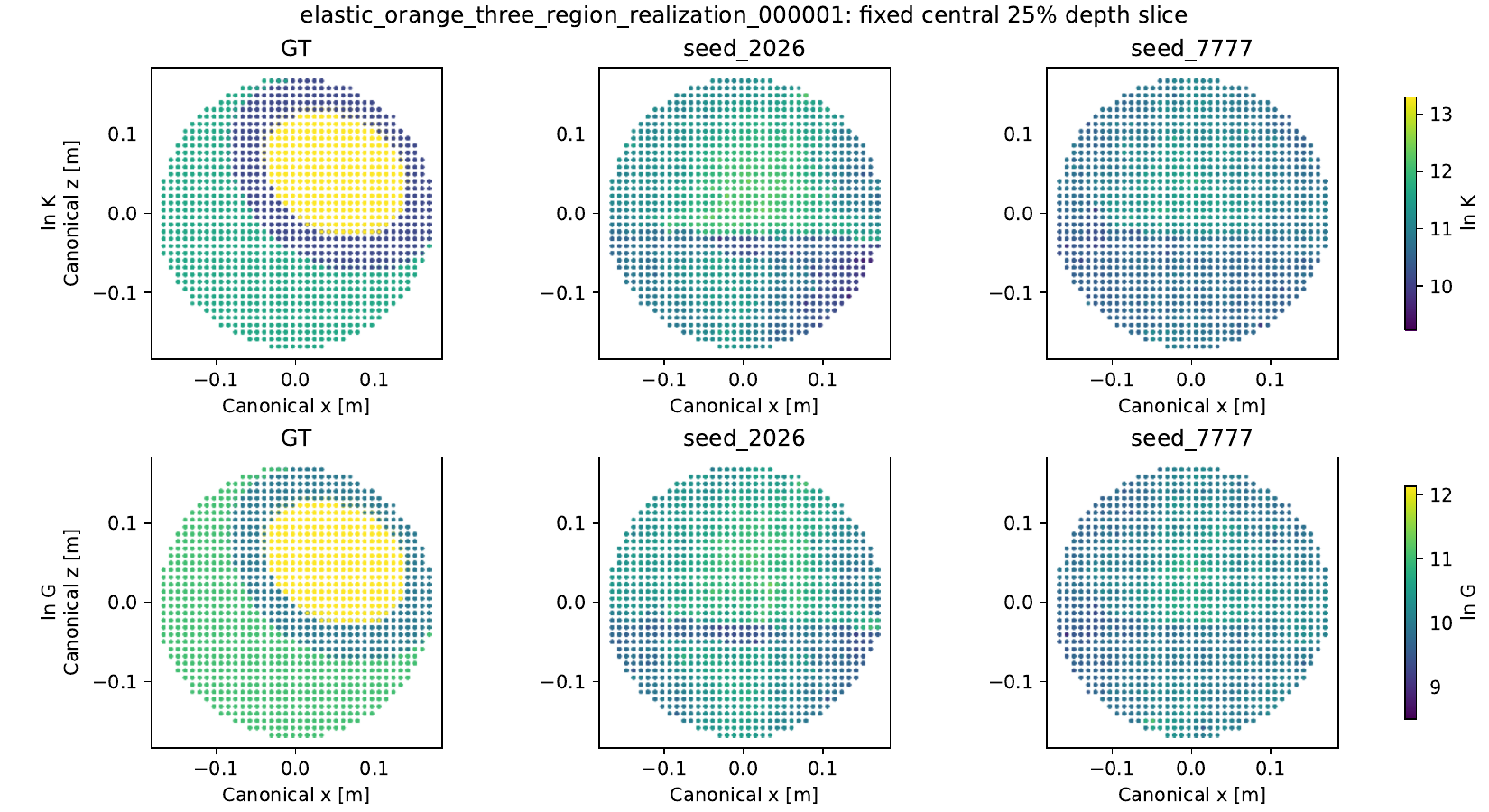}
\caption{Interior property-field slices for the Orange three-region example: GT and the two frozen one-interaction predictions. The candidates have different material fields despite similar observed-motion fits.}
\label{fig:supp-matched-fields}
\end{figure}

\begin{figure}[!htbp]\centering
\includegraphics[width=0.9\linewidth,height=0.25\textheight,keepaspectratio]{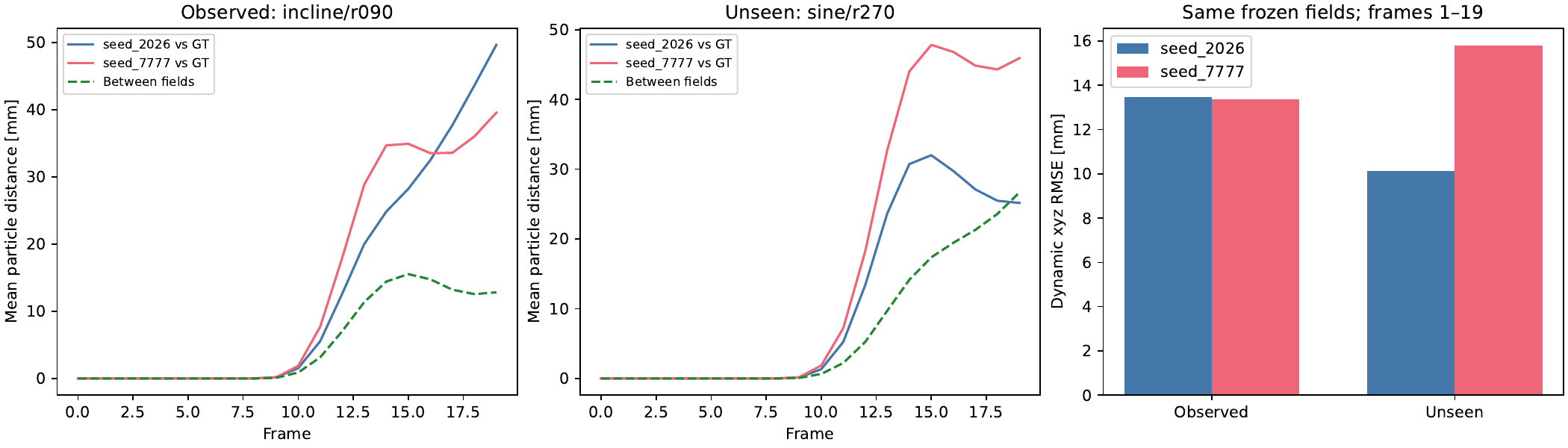}
\caption{Motion of the same frozen fields in the observed incline/$90^\circ$ and unseen sine/$270^\circ$ interactions. Left and middle show mean particle distances per frame; right shows xyz RMSE over dynamic frames 1--19. These are distinct metrics, reported with their respective definitions.}
\label{fig:supp-matched-motion}
\end{figure}

We examine saved Elastic diffusion predictions conditioned on one OBS interaction, using their diffusion-inference fields, including feasibility treatment, without gradient descent. The candidate set contains 32 object--distribution--realization instances with three diffusion seeds each, giving 96 within-instance seed pairs. A pair is retained when it uses the same observed interaction, its two observed xyz MSEs differ by at most $5\%$ of the larger value, its mean absolute $\ln K/\ln G$ field difference is at least $0.2$, and its mean inter-trajectory particle distance is at most $2\%$ of the initial object's maximum extent. Four pairs satisfy these conditions. Matching does not use GT property accuracy or unseen-interaction outcomes.

For each retained pair, the fields are frozen and simulated under a target interaction whose terrain and initial pose differ from the observation. The target is fixed before examining the target results: use sine/$270^\circ$ if both factors differ, otherwise the first valid interaction in the fixed terrain/pose enumeration. No target frame is used for fitting, gradient descent, early stopping, or seed selection. Table~\ref{tab:supp-all-motion-pairs} lists all four retained pairs. RMSE uses all object particles, three coordinates, and dynamic frames 1--19; the shared initial frame is excluded.

\begin{table}[!htbp]
\centering
\scriptsize
\caption{All pairs satisfying the observed-motion matching rule. A/B are the listed diffusion seeds. Each error entry gives A/B xyz RMSE in mm under the observed or preassigned unseen interaction.}
\label{tab:supp-all-motion-pairs}
\vspace{-2ex}
\begin{adjustbox}{max width=\linewidth}
\begin{tabular}{llllrr}
\toprule
Object / field & Seeds A/B & Observed & Unseen & Observed RMSE & Unseen RMSE\\
\midrule
Orange / two-region & 2026/7777 & incline/180 & sine/270 & 6.539/6.465 & 6.889/8.034\\
Strawberry / gradient & 17/7777 & sine/180 & flat/0 & 10.884/10.616 & 9.521/10.423\\
Orange / three-region & 2026/7777 & incline/90 & sine/270 & 13.470/13.384 & 10.127/15.794\\
Lemon / two-region & 17/2026 & sine/180 & flat/0 & 23.895/24.045 & 23.425/25.555\\
\bottomrule
\end{tabular}
\end{adjustbox}
\end{table}

\paragraph{Illustrative Orange three-region example.}
Figures~\ref{fig:supp-matched-fields} and~\ref{fig:supp-matched-motion} show realization 000001, with seeds 2026 (A) and 7777 (B). This illustration was chosen from the matched set after examining the target results; the complete matched set remains in Table~\ref{tab:supp-all-motion-pairs}. Their observed MSEs differ by only $1.26\%$, but their mean absolute log-field difference is $0.4308$. \textbf{Field A has lower property MAE and nearly the same observed motion RMSE as B, yet its unseen-interaction RMSE is $35.9\%$ lower} (Table~\ref{tab:supp-orange-example}). The example makes the ambiguity concrete: an observed-motion fit does not itself determine the interior property field or the prediction under a different excitation.

\section{Discussions}
\label{app:discussions}

\paragraph{Q1. What are our main contributions?}
\begin{itemize}[leftmargin=*]
\item \textbf{Research problem.} We formulate dense heterogeneous internal continuum-field identification from multi-view interaction videos, with direct field-level supervision and evaluation (Section~\ref{app:task-notation}).
\item \textbf{Multi-interaction identification.} We fuse complementary histories of the same object to constrain a shared physical field; Section~\ref{app:multiscene} details the order-invariant fusion.
\item \textbf{Gradient-guided diffusion.} Conditional diffusion infers the field, which differentiable-physics gradients further refine through the image objective in Section~\ref{app:mpm-refinement}.
\item \textbf{New dataset.} We contribute heterogeneous fields with multi-view videos under multiple interactions; Section~\ref{app:datasets} describes their generation and diversity.
\end{itemize}

\paragraph{Q2. Why are the cross-method comparisons limited to homogeneous objects?}
The PAC-NeRF, GIC, Spring-Gaus, and MASIV configurations in main-paper Table~4 use homogeneous identification setups and cannot represent the heterogeneous target fields. Section~\ref{app:baseline_protocol} therefore defines an observation-matched homogeneous comparison. For heterogeneous objects, main-paper Table~1 measures field error directly, Table~\ref{tab:supp-initialization-reference} compares spatial-field optimization, and Table~\ref{tab:heterogeneous_mean_comparison} isolates the predictive benefit of spatial variation.

\paragraph{Q3. Why use diffusion instead of deterministic regression?}
The matched predictors in Section~\ref{app:diffusion-vs-regression} share history features, width 256, hierarchy, and the parent-training mixture. Table~\ref{tab:diffusion-regression} reports test $R^2=-2.671515/-13.705970$ for regression versus $0.6377/0.4618$ for diffusion (Elastic/Plasticine), supporting diffusion for generalization to unseen objects.

\paragraph{Q4. What do diffusion inference and gradient descent each contribute?}
The paired study in Section~\ref{app:initialization-comparison} isolates both phases. Under the same online-time budget, diffusion gives $R^2=0.6377/0.4618$, versus $-0.4352/-1.0199$ for direct GD. Table~\ref{tab:supp-initialization-reference} further shows that 30 physics-based updates improve those diffusion fields to $0.8191/0.6319$, while identical additional updates from direct GD reach only $0.2578/-0.6343$. Diffusion provides a stronger initialization; gradient descent further improves recovery.

\paragraph{Q5. Does the DDIM ablation measure projection or gradient descent?}
Table~\ref{tab:ablation-ddim} in Section~\ref{app:method-34-35} varies DDIM steps and scores raw diffusion outputs. Table~\ref{tab:supp-projection} applies feasibility projection to the same outputs and shows negligible changes. This selected subset differs from the full reporting set; Table~\ref{tab:supp-initialization-reference} separately measures the paired gradient-descent gain, rather than subtracting scores across different sets.

\paragraph{Q6. Do negative converted-parameter scores imply poor material-field recovery?}
The $KG\gamma_y$ and $E\nu\tau_y$ coordinates describe the same field through Eq.~\eqref{eq:app-gk-to-enu}. Section~\ref{app:coordinates} explains how conversion couples errors through $K/G$ and $G\gamma_y$; Section~\ref{app:field_parameter_results} analyzes the additional sensitivity of $R^2$ to GT spatial variance. The small Gradient $\ln\tau_y$ variance $0.0942$ in Table~\ref{tab:supp-tau-variance} makes $R^2$ sensitive despite MAE $0.4076$. Tables~\ref{tab:plasticine_parameter_r2}--\ref{tab:decoded_parameter_mae}, the rollouts in Figure~\ref{fig:enu-sensitivity-c}, and unseen predictions in main-paper Table~3 jointly support good field recovery and predictive dynamics. Table~\ref{tab:controlled-parameter-dynamics} tests dynamic sensitivity through controlled perturbations.

\paragraph{Q7. Why evaluate physical fields beyond observed-motion fitting?}
In the matched-motion example of Section~\ref{app:matched-motion-example}, Table~\ref{tab:supp-orange-example} records similar observed xyz RMSE ($13.4697/13.3845$ mm), yet $35.9\%$ lower unseen RMSE for the field with lower property MAE ($10.1270$ versus $15.7942$ mm). Figures~\ref{fig:supp-matched-fields}--\ref{fig:supp-matched-motion} show the corresponding fields and motions; Table~\ref{tab:supp-all-motion-pairs} provides further pairs. Similar observed motion does not determine an equally predictive internal field.

\paragraph{Q8. Are the heterogeneous distributions fixed templates?}
No. Section~\ref{app:datasets} varies region layouts and values, core--shell proportions, and gradient profiles within each stochastic family. Table~\ref{tab:supp-diversity} quantifies variation across 320 fields, while Figures~\ref{fig:supp-elastic-two}--\ref{fig:supp-plastic-three} show distinct interiors at fixed geometry. Each realization also has 12 pose/terrain interactions; testing uses unseen geometries and independently sampled fields.

\paragraph{Q9. How robust is the method to reconstruction and tracking errors?}
Section~\ref{app:method-32} constructs OBS histories from calibrated multi-view videos rather than simulator-native trajectories. The training mixture in Section~\ref{app:history-source} uses $60\%$ GT, $25\%$ OBS, and $15\%$ structured corruptions. Table~\ref{tab:ablation-history-source} shows OBS $R^2$ increasing from $0.1763/0.0498$ with GT-only training to $0.6377/0.4618$, demonstrating robustness to the reconstruction errors represented in the benchmark.

\paragraph{Q10. Does requiring multiple controlled interactions make deployment impractical?}
Multiple observations are optional: HeteroPhys supports one, two, or four interactions. Main-paper Table~4 includes the single-interaction comparison, while Table~2 shows mean field $R^2$ improving from $0.0488$ to $0.7255$ from one to four interactions. The conditioning-scene rendering results in Table~\ref{tab:interaction_condition_rendering} also improve toward GT conditioning. Multiple interactions add complementary evidence rather than constitute a strict deployment requirement.

\paragraph{Q11. Why must the constitutive material family be specified?}
Section~\ref{app:task-notation} uses the known family $\chi$ to select the predicted channels and MPM law. The constitutive coordinates in Section~\ref{app:coordinates} give these channels physical meaning and enable direct evaluation against GT fields. Learning an unknown constitutive response is a different objective from identifying interpretable parameters under a specified law.

\paragraph{Q12. Can the framework handle complex object-to-object collisions?}
The evaluated setting in Section~\ref{app:datasets} identifies one target object under known terrain and interaction conditions. Jointly recovering two unknown fields would additionally require separate object reconstructions and coupled-contact constraints to distinguish their contributions to motion. This is a possible extension rather than a capability validated by the present experiments.

\end{document}